\documentclass[journal]{IEEEtran}
\usepackage{cite}
\usepackage{amsmath,amssymb,amsfonts}
\usepackage{graphicx}
\usepackage{array}
\usepackage{booktabs}
\usepackage{threeparttable}
\usepackage{longtable}
\usepackage{tabularx}
\newcolumntype{L}[1]{>{\raggedright\arraybackslash}p{#1}}
\usepackage{textcomp}
\usepackage{url}
\usepackage{balance}    
\makeatletter
\def\LT@makecaption#1#2#3{%
  \LT@mcol\LT@cols c{\hbox to\z@{\hss\parbox[t]\LTcapwidth{\footnotesize\centering #1{#2\\}#3\par\vskip 5pt}\hss}}}
\makeatother
\newcommand{\supptitle}[1]{{\scshape #1}}
\newcommand{\suppnote}[1]{\par\vspace{3pt}\parbox{\LTcapwidth}{\footnotesize\normalfont #1}}
\newcommand{\hd}[2][l]{\begin{tabular}[b]{@{}#1@{}}#2\end{tabular}}
\newcommand{\blockrow}[2]{\addlinespace[3pt]\multicolumn{#1}{@{}l}{\textbf{#2}}\\*\addlinespace[1pt]}

\newcommand{\roomfor}[1]{\par\begingroup\dimen0=\pagegoal\advance\dimen0 by -\pagetotal\ifdim\dimen0<#1\relax\newpage\fi\endgroup}

\begin{document}

\title{When Should Drones Detect Objects Onboard?\\ The Impact of Link Degradation}

\author{Goran Muric, Matthew Michelson, Adrien Bibal, and Steven Minton\\[3pt]
{\normalsize\itshape InferLink Corporation}%
\thanks{The authors are with InferLink Corporation, 4676 Admiralty Way, Suite 533, Marina del Rey, CA 90292 USA. Goran Muric is the corresponding author (e-mail: gmuric@inferlink.com).}%
\thanks{This work received no external funding.}}

\markboth{}{}

\maketitle

\begin{abstract}
Unmanned aerial vehicles (UAVs) can detect objects onboard or send their images to a ground station that runs a larger model. Limited bandwidth can require heavy image compression, while interference or jamming in contested environments can interrupt delivery. We wanted to find the point at which a drone should rely on its onboard model instead of sending images to the ground. Using aerial imagery and simulated radio links, we estimated how large a transmitted image must be for ground detection to match onboard accuracy and how much packet loss can erase the ground model's advantage. Running both models on the same received images allowed us to distinguish the effects of transmission from the benefit of using a larger model. We found that even modest packet loss can erase the accuracy advantage of a larger ground-based model. These findings can help researchers and practitioners develop more autonomous UAVs that recognize when to rely on onboard detection, well before communication with the ground station breaks down.
\end{abstract}


\section{Introduction}
\label{sec:1}

\IEEEPARstart{A}{ COMPACT} model onboard an unmanned aerial vehicle (UAV) can identify vehicles or people. Sending images to a ground station allows the object detection to be performed on a larger model, but compression and packet loss can erode its accuracy advantage. Surveys of UAV edge intelligence identify onboard computing capacity, bandwidth and link reliability as constraints on this choice \cite{mcenroe2022survey}. For a given model pair, how much image data must reach the ground for the larger model to match onboard accuracy? We call it the break-even file size: the size of a transmitted image at which the ground model, working on the received image, is exactly as accurate as the onboard model working on the original.

Limited bandwidth and packet loss are common in UAV networks \cite{coletta2023a2}. In remote or contested operations, a downlink may deliver only a fraction of its nominal rate, lose packets in bursts or drop out for several seconds.

Previous studies have examined parts of this question, from hardware comparisons on a fixed link \cite{erbayat2024trade} and latency-based switching between onboard and ground inference \cite{zhu2026real} to the effect of compression on a remote model \cite{rudol2024uav,obyrne2022impact,varga2022comprehensive,tsekhmystro2026yolo}. Some use measured accuracy to choose compression settings or where inference runs \cite{coletta2023a2,rudol2024uav,ran2018deepdecision}. Others benchmark packet loss in video tasks \cite{chang2022lost} or quantization and input degradation on COCO, a benchmark of everyday photographs \cite{karimov2025quantization}. To the best of our knowledge, no aerial detection study has compared onboard and ground accuracy while varying the codec, loss process and receiver.

We evaluated two inference paths on the same test images. A small object detection model ran onboard on the source image. A large model ran on the ground on the image reconstructed after compression and simulated transmission. To find where the larger model loses its advantage, we tested multiple conditions on each of three public datasets, VisDrone-DET \cite{zhu2022detection}, DroneVehicle \cite{sun2022drone} and SeaDronesSee \cite{varga2022seadronessee}. The conditions varied image file size, codec, packet-loss rate, burst length and receiver design. We also varied onboard input size, tiling and numerical precision.

In this study, we address the following research questions:

\begin{itemize}
  \item \textbf{RQ1.} On a loss-free link, what transmitted file size gives ground and onboard inference the same detection accuracy? How does it vary by codec and dataset?
  \item \textbf{RQ2.} At what packet-loss rate does ground inference lose its accuracy advantage? How do these thresholds depend on the receiver?
  \item \textbf{RQ3.} When the onboard model has to run on smaller input images, at what transmitted file size do ground and onboard inference reach the same accuracy?
\end{itemize}

We discovered that even modest packet loss could erase the accuracy advantage of the larger ground model. In our experiments with independently encoded images and simulated radio links, losing a small fraction of packets could leave many images incomplete. In those cases, a receiver that discarded incomplete images lost every object in them. A receiver that kept the intact regions of damaged images lost some accuracy but preserved the ground model's advantage at higher loss rates.

Sending images helps only when the ground model is clearly more accurate than the onboard model to begin with. On one of the three datasets, the two models were almost equally accurate on the original images, so sending images gave no clear gain even when every packet arrived.

The result also depended on the drone's computing limits: when the onboard model had to run on smaller images, its accuracy fell and the ground model could match it with smaller transmitted files.

\section{Related work}
\label{sec:2}

\subsection{Remote accuracy against the model's own baseline}
\label{sec:2.1}

One group of studies measures a model against its own accuracy on uncompressed input. In surveillance video, O'Byrne et al. found little change in F1 as the video bitrate was reduced \cite{obyrne2022impact}. In aerial imagery, accuracy losses grew as JPEG quality fell \cite{varga2022comprehensive,tsekhmystro2026yolo}, and small objects were most affected \cite{tsekhmystro2026yolo}. A\textsuperscript{2}-UAV used such measurements to choose network deployment and per-target compression in a four-UAV field trial, but all tasks ran at the edge \cite{coletta2023a2}. Corruption benchmarks found that larger classifiers and detectors with stronger backbones were more robust on average \cite{hendrycks2019benchmarking,michaelis2019benchmarking}, and that JPEG compression affected classifiers mainly at very low quality \cite{dodge2016understanding}. None of these studies compared the remote model with a model running onboard. Whether offloading improves accuracy at a given compression setting also depends on the accuracy of the smaller model on clean images.

\subsection{Comparisons with an onboard alternative}
\label{sec:2.2}

A smaller group compared remote inference with a model that runs on the device. DeepDecision chose between the two for mobile augmented reality, using measured accuracy, network conditions, battery use and processing delay \cite{ran2018deepdecision}. It scored accuracy against the large model's output on uncompressed video and evaluated links without packet loss. Rudol et al. measured detection accuracy on aerial footage across video bitrates and used it, with bandwidth and available computing resources, to assign models to the aircraft, a ground station or a remote server \cite{rudol2024uav}. They reported model assignments and map quality. The accuracy break-even and the effect of packet loss remained open. Other comparisons used fixed resizing and JPEG settings \cite{erbayat2024trade}, switched inference location on measured latency \cite{zhu2026real} or evaluated vision-language models on an LTE throughput trace \cite{azimi2026cloud}. These studies leave open how a large model on received images compares with a small model on clean images as the file size varies, and how packet loss and receiver design change that comparison.

Other work changes what is sent. Examples are a pipeline or network split between the aircraft and a server \cite{wang2018bandwidth,matsubara2023split,yu2026efficient}, semantic communication \cite{song2025uav}, hybrid telemetry that adds region-of-interest images to low-rate video \cite{trukhina2026hybrid}, coding for machines \cite{duan2020video} and server-driven streaming \cite{du2020server}. Our experiments compared models that ran entirely onboard or entirely on the ground.

\subsection{Burst loss and receiver design}
\label{sec:2.3}

Chang and Fu emulated lossy networks for four video tasks outside aerial object detection \cite{chang2022lost}. We modeled burst loss with the two-state Markov channel of Gilbert \cite{gilbert1960capacity} and Elliott \cite{elliott1963estimates}. Restart markers reset JPEG decoding at fixed intervals \cite{itu1992t81}, so a receiver that knows which packets are missing can decode the intact intervals of an incomplete file. We found no benchmark that measured aerial detection accuracy under burst loss.

\subsection{Resolution, tiling and quantization on edge hardware}
\label{sec:2.4}

Embedded hardware constrains the resolutions and numerical precisions available for onboard inference. Tiling, also called sliced inference, cuts an image into overlapping tiles, runs the model on each tile and merges the detections, which improves detection of small objects \cite{akyon2022slicing}, although a single higher-resolution pass outperformed tiling on VisDrone when the model could be trained at that resolution \cite{becker2026sliced}. Static INT8 quantization lowered model accuracy on clean COCO images \cite{karimov2025quantization}. Model speed has been benchmarked on Jetson Orin and Raspberry Pi boards \cite{rey2025performance}, but a survey found that most real-time aerial detection studies reported performance on desktop GPUs \cite{habash2025recent}.

We used the same source images and accuracy metric for both inference paths, and compared ground accuracy under compression, packet loss and different receiver designs with each onboard configuration.

\section{Method}
\label{sec:3}

\subsection{Models}
\label{sec:3.1}

We used two models from YOLO26 \cite{jocher2026ultralytics}, a recent generation of the YOLO (You Only Look Once) family of single-stage object detectors, which predict the boxes and classes of all objects in one pass over the image. YOLO26n, the smallest model in the family, served as the onboard model, and YOLO26x, the largest, served as the ground model. DroneVehicle labels each vehicle with an oriented box, one rotated to follow the vehicle's heading, so on that dataset we used the oriented-box variants of both models. VisDrone and SeaDronesSee use axis-aligned boxes, so there we used the standard variants (Section~\ref{sec:3.2} and Table~\ref{tab:1}). We trained all YOLO26 models on clean imagery.

\subsection{Datasets and splits}
\label{sec:3.2}

The datasets differ in image size, scene density and object size (Table~\ref{tab:1}). DroneVehicle \cite{sun2022drone} contains 640~$\times$~512 images of vehicles. Both models processed these images at their training resolution, so their input sizes matched. VisDrone-DET \cite{zhu2022detection} contains dense urban scenes with small pedestrians and cycles. The second SeaDronesSee object detection release \cite{varga2022seadronessee,kiefer2023workshop} contains much larger images with relatively few small objects per image.

\begin{table*}[!t]
\centering
\begin{threeparttable}
\caption{The three datasets and the models used on each}
\label{tab:1}
\setlength{\tabcolsep}{5pt}
\begin{tabular}{L{0.19\textwidth}L{0.21\textwidth}L{0.22\textwidth}L{0.28\textwidth}}
\toprule
\textbf{Characteristic} & \textbf{DroneVehicle RGB} & \textbf{VisDrone-DET} & \textbf{SeaDronesSee v2} \\
\midrule
Images evaluated & 8,980 & 1,610  & 1,547 \\
Image dimensions (px) & 640~$\times$~512 & 1400~$\times$~788 & 3840~$\times$~2160, up to 5456~$\times$~3632 \\
Object classes  & 5 classes  & 10 classes & 5 classes \\
Bounding boxes & Oriented boxes & Axis-aligned boxes & Axis-aligned boxes \\
Models (onboard / ground) & YOLO26n-obb / YOLO26x-obb & YOLO26n / YOLO26x & YOLO26n / YOLO26x \\
Baseline inference input & 640~px & 1920~px & 3840~px, up to 5456~px \\
Mean pixel count (megapixels) & 0.33 & 1.18 & 8.4 \\
\bottomrule
\end{tabular}
\begin{tablenotes}[flushleft]
\footnotesize\setlength{\labelsep}{0pt}
\item Baseline inference input is the onboard model's full input size, before the size reductions explained in Section~\ref{sec:3.7}. We use the mean pixel count to set file-size targets with the same number of bits per pixel on every dataset (Section~\ref{sec:3.5}).
\end{tablenotes}
\end{threeparttable}
\end{table*}

SeaDronesSee withholds the official test labels, so we evaluated on all 1,547 images in its official validation set. We created a separate validation split from the official training set by holding out every tenth block of 100 consecutive image identifiers. This yielded 900 images for validation and 8,030 for training. The Supplementary material gives the remaining evaluation details.

\subsection{Metrics}
\label{sec:3.3}

\textbf{Accuracy metric.} Our primary metric is AP50, average precision at an intersection-over-union (IoU) threshold of 0.5, averaged across classes \cite{padilla2021comparative}. We assigned one class per detection and used the COCO benchmark's method of computing it, which averages precision at 101 evenly spaced recall levels \cite{lin2014microsoft}. We computed IoU for exact rotated polygons on DroneVehicle and for axis-aligned boxes on the other datasets. We excluded ignored regions on VisDrone \cite{zhu2022detection} and followed the official SeaDronesSee protocol \cite{varga2022seadronessee}. An undelivered image produced no detections, so all labeled objects in that image counted as missed. We used AP50 for every link condition (Section~\ref{sec:3.6}) and every break-even estimate (defined below). For clean images and onboard variants (Section~\ref{sec:3.7}), the Supplementary material also reports AP50--95, mean AP across ten IoU thresholds from 0.50 to 0.95 \cite{lin2014microsoft}.

We estimated uncertainty with a paired cluster bootstrap \cite{efron1979bootstrap,field2007bootstrapping}. A bootstrap draws a new test set at random from the original one, with replacement, and recomputes the metric on it. We did this 1,000 times. Because neighboring images are correlated, we drew whole blocks of consecutive images or whole video sequences, called clusters, instead of single images (listed in the Supplementary material). The bootstrap was paired: we recomputed every condition on the same 1,000 resampled test sets. Each paired 95\% interval describes the AP50 difference between two evaluations of the same resampled images, ground minus onboard unless stated otherwise. It covers the variation that comes from which test images were sampled. At a tested setting, an interval entirely above zero favors ground inference. An interval entirely below zero favors onboard inference. An interval containing zero leaves the difference statistically unresolved.

\textbf{Break-even size.} Our main quantity is the break-even file size $\bar{s}$: the mean size of the transmitted files at which ground AP50 equals onboard AP50 on a loss-free link,
\begin{equation}
\label{eq:breakeven}
A_{\mathrm{ground}}(\bar{s}) = A_{\mathrm{onboard}}
\end{equation}
where $A$ denotes AP50. We tested only a limited set of file sizes, so $\bar{s}$ usually fell between two of them. We estimated it by linear interpolation between these two measurements, on a logarithmic scale of file size. The estimate therefore lies closer to the tested size whose ground AP50 is nearer to onboard AP50.

\textbf{Loss threshold.} Under packet loss, the corresponding quantity is the loss threshold: the packet-loss rate at which ground AP50 equals onboard AP50. We interpolated it in the same way between two tested loss rates, on a linear scale. For both quantities, repeating the estimate in each bootstrap replicate gave its 95\% interval. Both are estimates between two tested settings. To say that one model was better at a tested setting, we used the paired interval at that setting.

\subsection{Inference paths}
\label{sec:3.4}

\begin{figure*}[!t]
\centering
\includegraphics[width=0.85\textwidth]{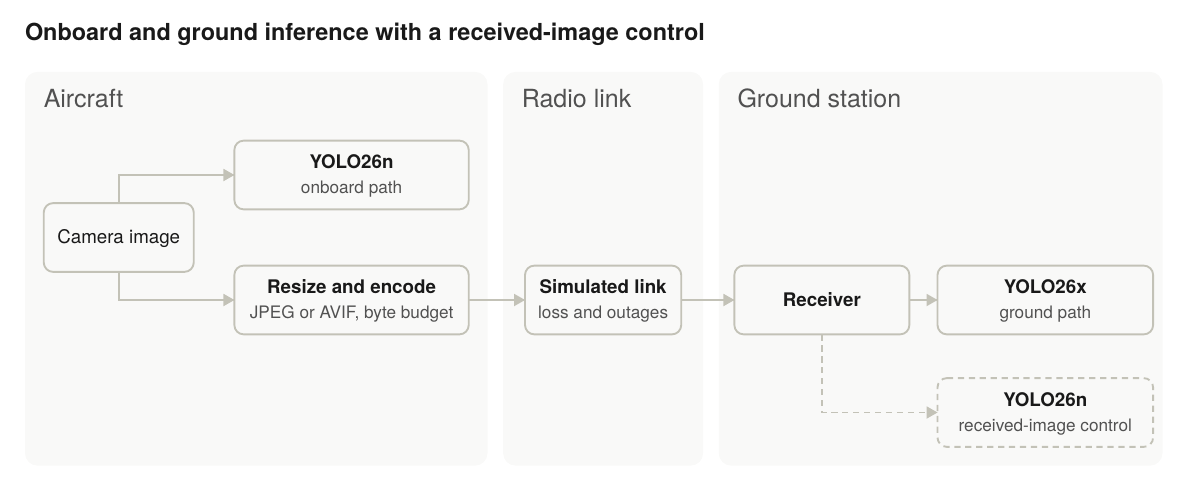}
\caption{Onboard and ground inference experimental setup. Onboard YOLO26n processes the source image. Ground-based YOLO26x and the YOLO26n control both process the reconstructed image. Comparing these two outputs isolates the effect of switching models on identical input pixels.}
\label{fig:1}
\end{figure*}

We ran three evaluations on each test image (Figure~\ref{fig:1}). The \textbf{onboard path} ran YOLO26n on the clean image. The \textbf{ground path} resized and encoded the image for a target byte budget, sent it over the simulated link and, on the ground, ran YOLO26x on the reconstruction. The \textbf{received-image control} ran YOLO26n on the same reconstruction.

The ground path compared with the onboard path gives the overall difference in AP50 between sending images and detecting onboard. Every break-even rests on this comparison. The control separates two reasons for that difference. Compared with the onboard path, it shows how much transmission alone changes YOLO26n's AP50 (\textit{link damage}). Compared with the ground path, it shows what the larger model adds on the same received images (\textit{model gain}). Supplementary Tables~S1--S3 report the control and the model gain for every condition, and Table~S7 reports both terms for six conditions.

\subsection{Link simulation}
\label{sec:3.5}

The simulator sent the test images in order at one image per second. We call this sequence a stream: all test images of one dataset, encoded with the same codec, file-size target and resolution. The sequence of good and bad channel periods was generated once for each stream and was not restarted between images. A bad period of sufficient duration could therefore affect several consecutive images. On the largest SeaDronesSee stream, where files took up to 3.8~s to send, a new image started every 4~s (Section~\ref{sec:3.6}).

\textbf{Encoding.} We encoded each image at its original size or at two-thirds, one-half or one-third of its side length, using the highest JPEG or AVIF \cite{han2021technical} quality setting whose file did not exceed the byte budget, the largest file size allowed for one image. We tested seven byte budgets on each dataset, from large to small, to cover light to heavy compression. To keep compression comparable across datasets, we set each budget as a fixed number of bits per source pixel and multiplied it by the dataset's mean pixel count (given in Table~\ref{tab:1}). The budgets ranged from 55.6 to 0.83~kB per image on DroneVehicle, from 200 to 3~kB on VisDrone and from 1,430 to 21.4~kB on SeaDronesSee (1.36 to 0.020 bits per pixel on each). The Supplementary material lists all seven for each dataset.

\textbf{Packetization and loss.} We split each encoded file into 1,400-byte packets and sent them at 3~Mbit/s, so a 200~kB VisDrone image took about half a second. We modeled burst loss with a two-state channel that alternated between good and bad periods of exponentially distributed length \cite{gilbert1960capacity,elliott1963estimates}. Every packet sent during a bad period was lost. Bad periods averaged 20 or 200~ms, and the link spent 1\%, 5\%, 10\% or 20\% of its time in the bad state. We call a link loss-free when the channel stayed in the good state throughout, so that every packet arrived. On a loss-free link, compression was the only thing that degraded the image.

\textbf{Receivers.} We compared two receivers. The whole-image receiver accepted a file only if every packet arrived, so a single lost packet cost every object in that image. The row-preserving receiver relied on the restart markers that the JPEG encoder inserted after each row of blocks. It used packet sequence numbers to find the rows affected by loss, masked them in gray and decoded the intact rows in their original positions. We also tested one extra variant alongside the two: decoding the damaged file with libjpeg, the standard open-source JPEG library. This decoder shifted the surviving rows upward across the gaps. The Supplementary material gives the remaining encoder and receiver settings.

\begin{figure*}[!t]
\centering
\includegraphics[width=0.9\textwidth]{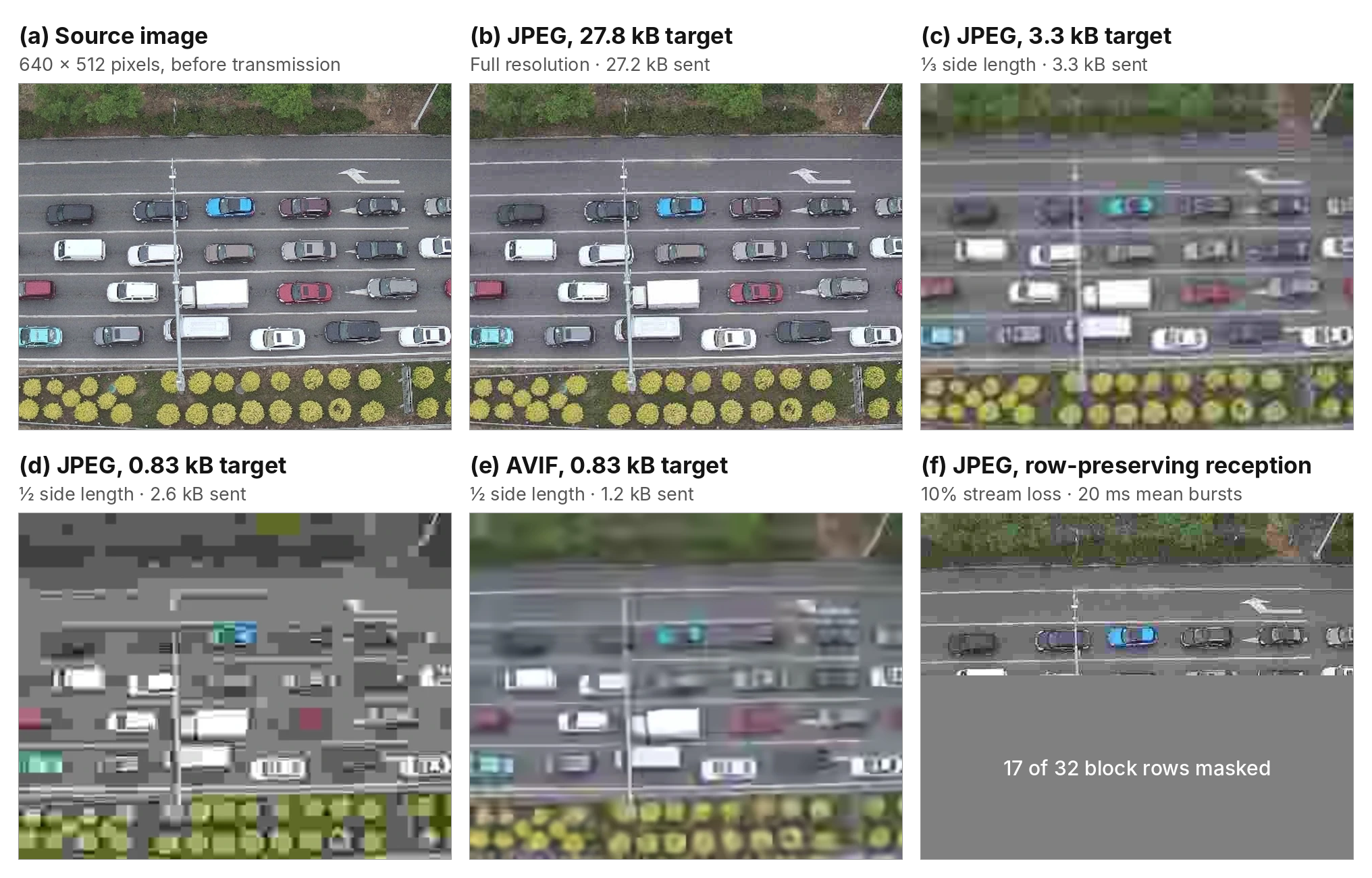}
\caption{DroneVehicle test image 03095 (640~$\times$~512 pixels). (a) Source image. (b, c) JPEG at target sizes of 27.8 and 3.3~kB. (d, e) JPEG and AVIF at half the original side length and a common target of 0.83~kB. (f) Full-resolution JPEG at a 13.9~kB target, with 10\% stream packet loss and 20~ms mean bursts. In this example, 60\% of the image bytes are missing and the receiver masks 17 of 32 block rows in gray.}
\label{fig:2}
\end{figure*}

Figure~\ref{fig:2} illustrates how compression and packet loss alter a single test image.

\subsection{Experimental conditions}
\label{sec:3.6}

We evaluated 71 conditions per dataset. A condition is one fixed combination of encoding and link settings, such as the codec, byte budget, encoding resolution, loss rate, burst length and receiver, applied to every test image of the dataset. They covered loss-free compression with both codecs and burst packet loss. The remaining conditions tested link outages, and the Supplementary material describes them and their results. Supplementary Tables~S1--S3 list every condition and its result, and Tables~S4--S6 report the onboard variants.

A loss threshold (Section~\ref{sec:3.3}) exists only where ground detection is more accurate than onboard detection when every packet arrives. We therefore measured the thresholds on each dataset's largest JPEG stream. We ran the same burst-loss conditions on a smaller stream as well. On the SeaDronesSee stream, images took 2.6~s on average to send, so the simulator sent one every 4~s.

\subsection{Onboard input size, tiling and precision}
\label{sec:3.7}

To emulate tighter onboard computing constraints, we varied the onboard baseline in three ways. First, YOLO26n ran at smaller input sizes, with the whole image shrunk to fit. Second, it ran at reduced numerical precision. Third, it ran with tiling. Tiling keeps the image at full size and cuts it into smaller overlapping pieces, called tiles. The model processed each tile separately at the smallest input size, and the detections from all tiles were then combined into one result for the whole image. Small objects keep their detail this way, but the model has to run several times per image.

For each onboard configuration, we located the mean file size at which the measured ground AP50 curve reached that configuration's AP50. The Supplementary material describes these configurations and the hardware used for timing in more detail.

\section{Results}
\label{sec:4}

The results show when detecting onboard is the more accurate choice and when sending images to the ground is. Sending images pays off only if the link can carry large enough files and loses few enough packets. In Section~\ref{sec:4.1} we discuss the file sizes, and so the throughput, that a link must support for ground detection to match onboard detection. Below the specific file size, onboard detection is more accurate. In Section~\ref{sec:4.2} we discuss the packet-loss rate above which onboard detection is more accurate again, even when the files are large enough. Section~\ref{sec:4.3} shows how the file-size limit falls when the drone has to run its model at a smaller input size.

\subsection{Limited throughput: break-even file sizes on a loss-free link}
\label{sec:4.1}

The ground model's advantage depended first on how much better the larger model was on clean images. YOLO26x exceeded YOLO26n by 0.024 AP50 on DroneVehicle (paired 95\% interval [0.017, 0.032]) and by 0.083 on VisDrone ([0.073, 0.092]) (Table~\ref{tab:2}). On SeaDronesSee, where YOLO26n processed each image at its native resolution, the estimated advantage was 0.010 AP50, and its interval ([$-$0.001, +0.042]) included zero.

\begin{table*}[!t]
\centering
\begin{threeparttable}
\caption{Detection accuracy (AP50) of both models on the original images and on transmitted images}
\label{tab:2}
\begin{tabular}{l@{\hspace{14pt}}ll@{\hspace{14pt}}ll@{\hspace{14pt}}ll}
\toprule
 & \multicolumn{2}{c}{\textbf{DroneVehicle}} & \multicolumn{2}{c}{\textbf{VisDrone}} & \multicolumn{2}{c}{\textbf{SeaDronesSee}} \\
\cmidrule(lr){2-3}\cmidrule(lr){4-5}\cmidrule(lr){6-7}
\textbf{Model} & \textbf{Original} & \textbf{Transmitted} & \textbf{Original} & \textbf{Transmitted} & \textbf{Original} & \textbf{Transmitted} \\
\midrule
YOLO26n (onboard model) & 0.702 [0.687, 0.718] & 0.698 & 0.427 [0.404, 0.451] & 0.409 & 0.899 [0.840, 0.931] & 0.899 \\
YOLO26x (ground model) & 0.727 [0.709, 0.743] & 0.722 & 0.510 [0.488, 0.533] & 0.491 & 0.909 [0.876, 0.939] & 0.907 \\
\bottomrule
\end{tabular}
\begin{tablenotes}[flushleft]
\footnotesize\setlength{\labelsep}{0pt}
\item Brackets give 95\% bootstrap intervals. The transmitted images are each dataset's largest JPEG files, delivered without packet loss. YOLO26n on transmitted images is the received-image control (Section~\ref{sec:3.4}). The values on transmitted images are point estimates.
\end{tablenotes}
\end{threeparttable}
\end{table*}

\begin{figure*}[!t]
\centering
\includegraphics[width=\textwidth]{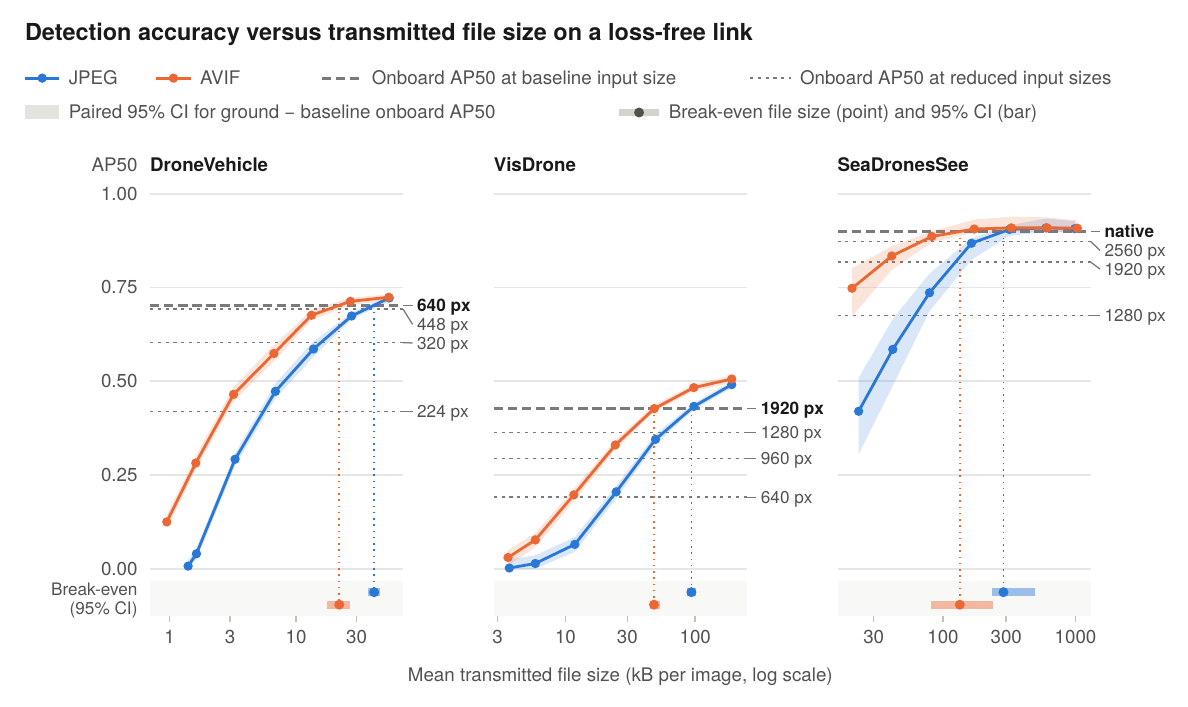}
\caption{Ground AP50 versus mean transmitted file size on a loss-free link. Each codec curve uses the encoding resolution with the highest test AP50 at each target budget. The heavy dashed line marks baseline onboard AP50. Shading gives the paired 95\% bootstrap interval for ground minus baseline onboard AP50, shifted to the scale of the ground curve. The strip below each panel shows the break-even file sizes and their 95\% intervals (Table~\ref{tab:3}). Dotted lines show onboard AP50 at reduced input sizes (Section~\ref{sec:4.3}). Tables~S4--S6 report tiled and INT8 results, all within 0.05 AP50 of baseline.}
\label{fig:3}
\end{figure*}

On a loss-free link, JPEG reached parity at 41~kB per image on DroneVehicle, 93~kB on VisDrone and 286~kB on SeaDronesSee, and AVIF at about half those sizes (Table~\ref{tab:3} and Figure~\ref{fig:3}). For a drone viewing scenes like those in DroneVehicle, this means that if the link cannot carry about 41~kB per JPEG image (0.33~Mbit/s), keeping detection onboard gives higher accuracy. The SeaDronesSee estimate is much less certain than the other two, as explained below. At one image per second, the JPEG sizes correspond to a throughput of 0.33, 0.75 and 2.3~Mbit/s, so each break-even can also be read as the lowest throughput at which sending images matches onboard accuracy. Below these sizes, onboard detection was more accurate.  A crossing is the file size at which the two estimates are equal, and a clear ground advantage can require a larger file. On VisDrone at the 100~kB JPEG target (98~kB sent), ground AP50 was 0.006 above onboard AP50, with a paired interval of [$-$0.003, +0.015] that included zero. At 200~kB, the next budget tested, the difference was 0.064 ([0.055, 0.073]).

\begin{table*}[!t]
\centering
\begin{threeparttable}
\caption{Break-even file sizes on a loss-free link: the smallest transmitted file at which ground AP50 matches onboard AP50}
\label{tab:3}
\begin{tabular}{llll}
\toprule
\textbf{Codec} & \textbf{DroneVehicle} & \textbf{VisDrone} & \textbf{SeaDronesSee} \\
\midrule
JPEG & 41.3~kB (0.33~Mbit/s) [36.8, 45.7] & 93.4~kB (0.75~Mbit/s) [86.8, 101.0] & 286~kB (2.3~Mbit/s) [236, 493] \\
AVIF & 21.9~kB (0.18~Mbit/s) [17.5, 26.7] & 48.1~kB (0.38~Mbit/s) [45.2, 53.5] & 134~kB (1.1~Mbit/s) [81, 238] \\
\bottomrule
\end{tabular}
\begin{tablenotes}[flushleft]
\footnotesize\setlength{\labelsep}{0pt}
\item Brackets give 95\% bootstrap intervals in kB. Values in parentheses give the throughput needed to send one image of that size per second.
\end{tablenotes}
\end{threeparttable}
\end{table*}

The SeaDronesSee crossings are much less certain. JPEG reached parity near 286~kB (95\% interval [236, 493]) and AVIF near 134~kB ([81, 238]). On this dataset the two models were nearly equal on clean images, so the crossing does not mark a size above which sending images clearly helps.

Selecting the encoding resolution with the highest test AP50 can favor ground inference. When we instead selected each dataset's resolution using the other two datasets, four of the six break-even estimates were unchanged. The JPEG estimates rose from 41 to about 44~kB on DroneVehicle and from 93 to about 100~kB on VisDrone (Table~\ref{tab:3}).

On the original DroneVehicle images, the larger model (YOLO26x) was more accurate. When both models processed the same full-resolution JPEGs encoded to a 13.9~kB target, the smaller model (YOLO26n) scored higher, with AP50 of 0.585 compared with 0.509 for YOLO26x. When the images were resized to half their original width and height before encoding at the same target size, YOLO26x scored higher by 0.016 AP50.

\subsection{Packet loss and receiver design}
\label{sec:4.2}

\begin{figure*}[!t]
\centering
\includegraphics[width=\textwidth]{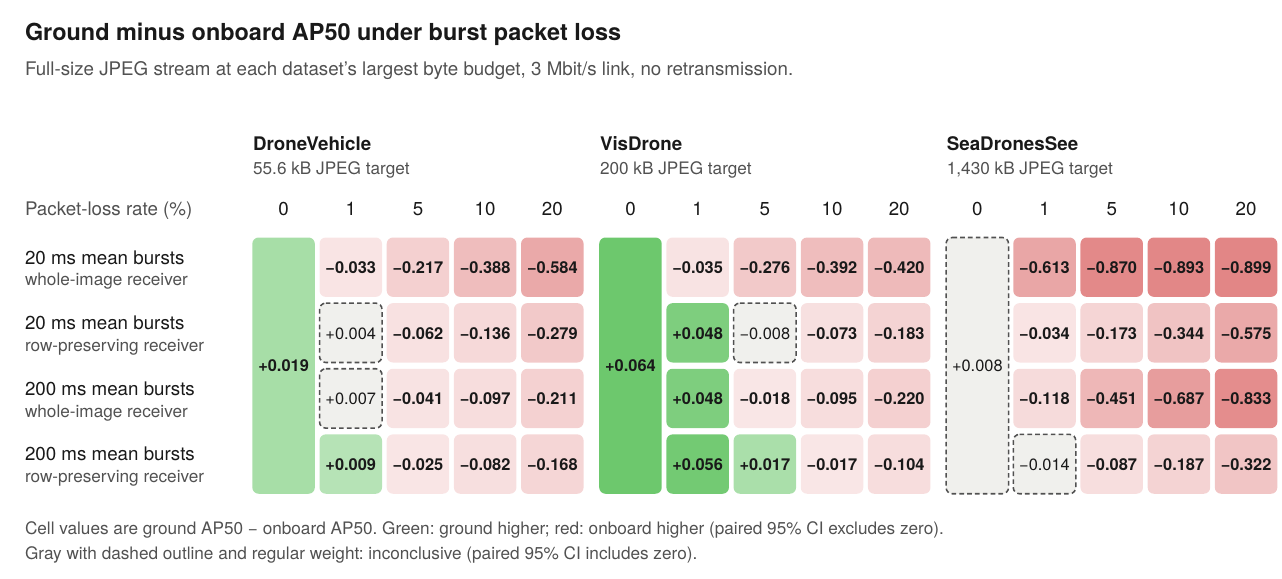}
\caption{Ground minus onboard AP50 on the largest JPEG stream for each dataset. Each cell corresponds to a packet-loss rate, mean burst length and receiver. The 0\% column gives the loss-free difference, which does not depend on burst length or receiver. Cell values are signed AP50 differences. Colors indicate whether the paired 95\% interval lies above zero (ground higher), below zero (onboard higher) or includes zero (inconclusive). Tables~S1--S3 give the intervals, without adjustment for multiple comparisons.}
\label{fig:4}
\end{figure*}

The results in Section~\ref{sec:4.1} were obtained with no packet loss. This section reports what happened when the link lost packets and some images arrived incomplete. We test it with two types of receivers: 1) the whole-image receiver completely discarded an incomplete image, and 2) the row-preserving receiver did not discard the complete image but only the missing rows, keeping the intact rows. To test how much packet loss the ground model's advantage could absorb, we sent each dataset's largest JPEG stream over the simulated link at four loss rates, two mean burst lengths and with each of these two receivers, and compared ground AP50 under loss with onboard AP50 on clean images. Figure~\ref{fig:4} shows how these differences changed under burst loss. Table~\ref{tab:4} reports the thresholds for all three datasets. On SeaDronesSee, ground detection was not clearly ahead even without loss and was behind at every tested loss rate, so each threshold lies below the lowest rate tested. On DroneVehicle and VisDrone, the standard deviation of ground AP50 across the three channel seeds was at most 0.013. On the smaller stream (50~kB on VisDrone and the matching sizes on the other datasets), ground AP50 was not higher than onboard AP50 even without loss, so that stream gives no threshold.

\begin{table*}[!t]
\centering
\begin{threeparttable}
\caption{Loss thresholds for the largest JPEG stream on each dataset}
\label{tab:4}
\setlength{\tabcolsep}{5pt}
\begin{tabular}{lllll}
\toprule
\textbf{Loss condition (mean duration)} & \textbf{Receiver} & \textbf{DroneVehicle (55.6~kB target)} & \textbf{VisDrone (200~kB target)} & \textbf{SeaDronesSee (1,430~kB target)} \\
\midrule
Burst loss (20~ms) & Whole-image & 0.37\% [0.23, 0.52] & 0.64\% [0.55, 0.74] & $<$1\% \\
Burst loss (20~ms) & Row-preserving & 1.3\% [0.8, 1.7] & 4.4\% [3.8, 5.1] & $<$1\% \\
Burst loss (200~ms) & Whole-image & 1.6\% [0.9, 2.3] & 3.9\% [3.3, 4.6] & $<$1\% \\
Burst loss (200~ms) & Row-preserving & 2.1\% [1.2, 3.0] & 7.5\% [6.1, 9.1] & $<$1\% \\
\bottomrule
\end{tabular}
\begin{tablenotes}[flushleft]
\footnotesize\setlength{\labelsep}{0pt}
\item Every entry is a packet-loss rate: the percentage of packets lost at which estimated ground AP50 equals onboard AP50. Brackets give 95\% bootstrap intervals. Without loss, ground AP50 exceeded onboard AP50 by 0.019 on DroneVehicle, 0.064 on VisDrone and 0.008 on SeaDronesSee (Figure~\ref{fig:4}). On SeaDronesSee, the interval of that loss-free difference includes zero and estimated ground AP50 was lower at every tested nonzero loss rate, so each threshold lies below the lowest rate tested and cannot be estimated more precisely.
\end{tablenotes}
\end{threeparttable}
\end{table*}

On VisDrone, \textbf{1\% packet loss left 21.1\% of images incomplete}. Each image in the stream with a 200~kB JPEG target spanned about 137 packets, and loss bursts averaged 20~ms. When the receiver discarded incomplete images, the ground model went from scoring 0.064 AP50 above the onboard model on the loss-free link to scoring 0.035 below it (Figure~\ref{fig:4}).

Keeping the intact rows of damaged JPEGs increased the packet-loss rate at which ground and onboard detection achieved equal AP50. For bursts averaging 20~ms, the estimated loss threshold rose from 0.64\% to 4.4\% on VisDrone and from 0.37\% to 1.3\% on DroneVehicle (Table~\ref{tab:4}). Standard libjpeg decoding gave an intermediate result on VisDrone, with an estimated loss threshold of about 2\% in a single simulation run. At the same overall loss rate, bursts averaging 200~ms interrupted fewer images, and both the whole-image and row-preserving receivers tolerated higher loss rates before ground AP50 fell below onboard AP50 (Table~\ref{tab:4}).

On SeaDronesSee, the ground model had little initial advantage. On the largest JPEG stream, its loss-free AP50 exceeded onboard AP50 by 0.008, and the paired 95\% confidence interval included zero. The onboard model had higher estimated AP50 at every nonzero loss rate tested (Figure~\ref{fig:4}). Given the uncertainty in the initial difference, we report no loss threshold for this dataset.

\subsection{Effect of onboard input size}
\label{sec:4.3}

\begin{figure}[!t]
\centering
\includegraphics[width=\columnwidth]{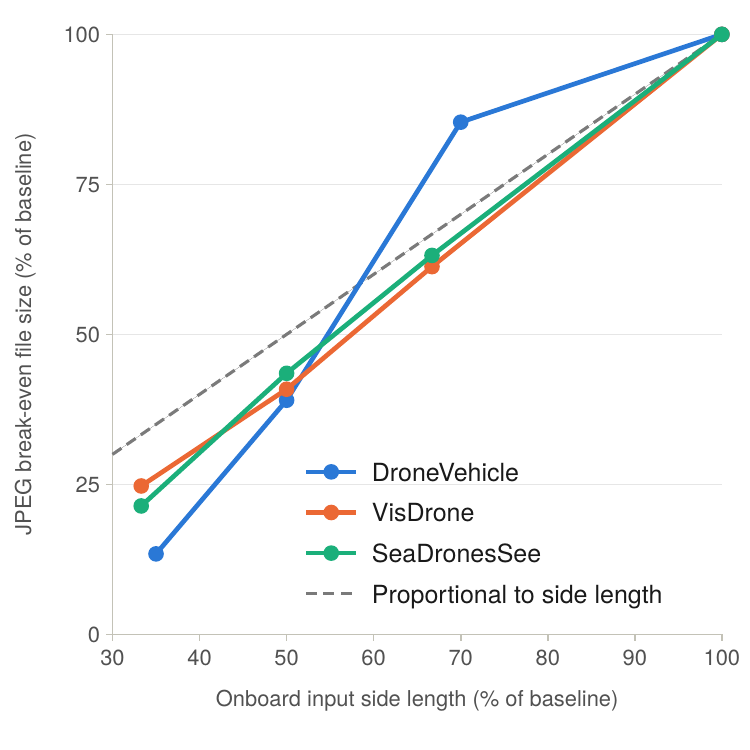}
\caption{JPEG break-even file size versus onboard input side length. Each axis is normalized to its own baseline for that dataset. The dashed line shows the break-even sizes expected if file size were proportional to input side length.}
\label{fig:5}
\end{figure}

The results above were obtained with the onboard model running at its full input size. A drone with a weaker onboard computer may have to shrink each image before running the model. Small objects then become harder to detect, and onboard AP50 drops. The ground model has a lower score to match, so it can match it with a smaller, more heavily compressed image. On VisDrone, halving the onboard input side length from 1920 to 960~px lowered onboard AP50 from 0.427 to 0.294, and the JPEG break-even file size fell from 93 to 38~kB. On all three datasets, halving the input side length lowered the JPEG break-even file size to 39--44\% of baseline (Figure~\ref{fig:5}). For example, Figure~\ref{fig:5} shows that reducing the onboard input side length on VisDrone to 67\% of baseline (1280~px) lowered the JPEG break-even file size to 61\% of baseline (from 93 to 57~kB). The file size below which the onboard model is more accurate therefore depends on the onboard input size, and so does the point at which a drone should switch between ground and onboard detection.

\section{Discussion}
\label{sec:5}

\subsection{When is ground detection more accurate?}
\label{sec:5.1}

A ground model can outperform an onboard model on the individual images it receives yet be less accurate across all the images the aircraft captures. In one of our experiments, how the receiver handled incomplete images determined which model was more accurate. The compressed images retained enough detail for the larger ground model to outperform the onboard model on a loss-free link (Tables~\ref{tab:2} and~\ref{tab:3}). But each image was split into many packets, so even a single missing packet could cause the receiver to discard the entire image. In our simulations, losing just 1\% of packets in short bursts left more than one in five images incomplete. When the receiver discarded these images, the ground model missed every object in them. Its advantage on the remaining images could no longer compensate for those misses. At the same loss rate, keeping intact image rows allowed the ground model to detect enough objects in damaged images to retain its advantage (Table~\ref{tab:4}). The loss rate at which onboard detection becomes more accurate therefore depends on how much of each damaged image the receiver can still use.

After compression, the ground model had a smaller lead on DroneVehicle than on VisDrone, so a smaller drop in AP50 was enough to erase it. On SeaDronesSee, even the original images showed no clear ground advantage. When the models perform similarly, transmitting images may offer little benefit even if compression preserves most of the ground model's accuracy \cite{obyrne2022impact,varga2022comprehensive,tsekhmystro2026yolo}.

Encoding resolution could also reverse the ranking. On DroneVehicle, the smaller model was more accurate on heavily compressed, full-resolution JPEGs. Halving the image dimensions before encoding at the same target size restored the larger model's advantage.

The break-even file size is the size of a transmitted image at which the ground model, working on the received image, is as accurate as the onboard model working on the original. Below that size, onboard detection is more accurate. It depends on how much detail survives compression and how accurately the aircraft can detect objects on its own. On DroneVehicle and VisDrone, switching from JPEG to AVIF roughly halved the number of bytes the ground model needed to match onboard AP50 on a loss-free link. The accuracy target stayed the same. AVIF is therefore the better choice when throughput is the limit. Reducing the onboard model's input resolution had a different effect. Halving both input dimensions left the onboard model with one quarter as many pixels and reduced its AP50. The ground model could then match that lower AP50 with more heavily compressed images. Across all three datasets, the JPEG break-even file size fell to 39--44\% of its original value. When onboard computing power limits input resolution, even a small JPEG may therefore suffice to match onboard performance. A smaller break-even file can thus come at the cost of lower detection accuracy, which is why file size and AP50 should be reported together.

\subsection{Limitations}
\label{sec:5.2}

We simulated a fixed-rate link without retransmission and encoded each image independently. Video coding can reduce the number of bytes per frame, but errors can propagate across frames. Recorded radio traces would help establish how sensitive the loss thresholds are to the timing of packet loss in flight.

We evaluated one model pair and trained each configuration once on clean images. Training on degraded images could change the relative accuracy of the two models. We also emulated onboard computing constraints on a data-center GPU. Evaluating a switching policy in flight would require measurements of latency and energy use on the intended hardware \cite{erbayat2024trade}.

\section{Conclusion}
\label{sec:6}

Even modest packet loss can erase the accuracy advantage of a larger ground-based model. Across all three datasets, the smaller onboard model achieved higher AP50 when the link lost just 1\% of packets in bursts and the receiver discarded incomplete images. Preserving intact image regions allowed the ground model to tolerate higher loss rates, while more efficient compression reduced the bandwidth required to match onboard accuracy.

These findings are particularly relevant to UAVs operating in contested environments, where reliable communication with a ground station cannot be taken for granted. Our results suggest that onboard detection may be preferable even when the communication link remains operational. By estimating the conditions under which onboard detection becomes more accurate, this work provides a basis for deciding when a UAV should rely on its own computational resources. We hope these findings will help researchers and practitioners develop more autonomous UAVs capable of adapting to changing communication conditions.

\section*{Declarations}

\textbf{Data availability.} DroneVehicle, VisDrone-DET and SeaDronesSee are available from their maintainers \cite{zhu2022detection,sun2022drone,varga2022seadronessee,kiefer2023workshop}. Supplementary Tables~S1--S3 report the link conditions, Tables~S4--S6 report the onboard variants, Table~S7 reports the decomposition for six conditions and Table~S8 reports AP50--95 on the original images. Per-image results are available from the corresponding author on reasonable request.

\textbf{Code availability.} The link simulator, the evaluation scripts and the analysis code are available from the corresponding author on reasonable request.

\textbf{Ethics.} The study used only previously published, public aerial image datasets. It involved no new data collection and no human participants.

\textbf{Author contributions.} Goran Muric contributed conceptualization, methodology, software, investigation, formal analysis, data curation, visualization and writing of the original draft. Matthew Michelson, Adrien Bibal and Steven Minton each contributed supervision and manuscript review and editing.

\textbf{Competing interests.} All authors are employed by InferLink Corporation. The authors declare no other competing interests.

\textbf{Funding.} This work received no external funding.

\section*{Acknowledgment}
\textbf{Use of AI tools.} We used Claude (Anthropic) to analyze experiment reports, edit the manuscript, and draw the figures. We checked the reported numbers against the experiment records, reviewed and edited the material, and take responsibility for the paper. We used ChatGPT (OpenAI) for a subsequent language edit.

\IEEEtriggeratref{28}
\IEEEtriggercmd{\balance}

\clearpage
\onecolumn
\setcounter{table}{0}
\setcounter{equation}{0}
\renewcommand{\thetable}{S\arabic{table}}
\renewcommand{\theequation}{S\arabic{equation}}
\providecommand{\theHtable}{}\renewcommand{\theHtable}{supp.\arabic{table}}
\providecommand{\theHequation}{}\renewcommand{\theHequation}{supp.\arabic{equation}}
\setlength{\LTcapwidth}{\textwidth}
\setlength{\LTpre}{8pt}
\setlength{\LTpost}{8pt}
\setcounter{LTchunksize}{8}
\section*{Supplementary Material}
\label{sec:supp}
This supplement gives every condition behind the paper. Tables S1 to S3 list all link conditions with their results, and Tables S4 to S6 list all onboard variants. Table S7 gives both orderings of the accuracy decomposition for six conditions, including the reversal reported in Section~\ref{sec:4.1} of the paper, and Table S8 gives AP50--95 for both models on the original images. The numbers are those of the experiment reports.

\textbf{Reading Tables S1 to S3.} \textit{Ground AP50} is the large model's AP50 on the delivered images. For the loss and outage conditions on DroneVehicle and VisDrone it is the mean of three channel seeds, followed by the standard deviation across seeds. \textit{Ground $-$ onboard} is the difference from the onboard path on clean images, with its 95\% paired cluster-bootstrap interval. \textit{Control AP50} is the onboard model run on the same delivered images, and \textit{Model gain} is ground minus control. \textit{Delivered} is the fraction of images the receiver kept. \textit{Mean kB} is the mean size of the files sent. Byte budgets in block headings and condition names are already scaled to the dataset, and \textit{encoding resolution} is the fraction of the image side at which the image is encoded.

\textbf{Condition blocks in Tables S1 to S3.} The letter that starts each condition id names its block. Each block heading in Tables S1 to S3 gives the settings that all of its conditions share, with byte budgets scaled to the dataset, and the Condition column gives what varies. Section~\ref{sec:3.5} of the paper describes the simulator settings, and Section~\ref{sec:3.6} describes the condition set.

{\footnotesize\par\vspace{4pt}\noindent
\begin{tabularx}{\textwidth}{@{}L{1.62in}rX@{}}
\toprule
\textbf{Block} & \textbf{Conditions} & \textbf{What the block tests} \\
\midrule
A \textperiodcentered{} JPEG byte-budget ladder & 16 & JPEG images sent without loss. The seven byte budgets correspond to 1.36, 0.68, 0.34, 0.17, 0.081, 0.041 and 0.020 bits per pixel at the dataset's mean pixel count: 55.6, 27.8, 13.9, 6.95, 3.34, 1.67 and 0.834~kB on DroneVehicle; 200, 100, 50, 25, 12, 6 and 3~kB on VisDrone; and 1,430, 715, 357, 179, 85.8, 42.9 and 21.4~kB on SeaDronesSee. Each byte budget is tried at one to three encoding resolutions. \\
B \textperiodcentered{} AVIF byte-budget ladder & 16 & The same byte budgets and encoding resolutions with AVIF as the codec. \\
C \textperiodcentered{} Burst packet loss & 16 & The full-size JPEG stream at 0.34 bits per pixel (13.9~kB on DroneVehicle, 50~kB on VisDrone, 357~kB on SeaDronesSee) on a 3~Mbit/s link that loses 1, 5, 10 or 20\% of packets, in bursts that average 20 or 200~ms. Each case is run with two receivers. The \textit{whole-image} receiver keeps an image only if every packet arrived. The \textit{row-preserving} receiver decodes the intact rows in place and paints the rows hit by lost packets gray. \\
E \textperiodcentered{} Link outages & 3 & The stream of block C with complete dropouts that average 2~s and take up 10, 30 or 50\% of the time, with the whole-image receiver. \\
I \textperiodcentered{} Reference & 1 & The clean image with no link. Its row gives the ground model's AP50 on clean images. \\
J \textperiodcentered{} Burst packet loss, largest budget & 16 & Block C repeated on the full-size JPEG stream at the largest byte budget: 55.6~kB on DroneVehicle, 200~kB on VisDrone and 1,430~kB on SeaDronesSee. \\
K \textperiodcentered{} Link outages, largest budget & 3 & Block E repeated on the same stream as block J. \\
\bottomrule
\end{tabularx}\par\vspace{6pt}}

\textbf{Reading Tables S4 to S6.} Every variant runs YOLO26n on the clean test images. \textit{Change from baseline} is the paired difference from the first row. The break-evens are interpolated on the ground curves of Tables S1 to S3, at the best encoding resolution for each byte budget, and the last column is the clean ground AP50 minus the variant's AP50. Brackets are 95\% bootstrap intervals.

\textbf{Evaluation details.} The reference evaluation used FP16 and a minimum confidence score of 0.001. We retained up to 300 detections per image, or 500 on VisDrone. For SeaDronesSee, the evaluation used only the 100 highest-confidence detections in each image. For each model, we selected the confidence threshold that maximized F1 on the clean validation split. On SeaDronesSee, that split was the 900 images held out from the official training set (Section~\ref{sec:3.2} of the paper). We used the threshold to compute precision and recall at a fixed operating point across all link conditions. AP50 uses the ranked detections and is independent of the F1-selected threshold, so the threshold plays no role in the primary outcome. The encoding resolution used to estimate break-even was a separate choice (Section~\ref{sec:4.1} of the paper).

\textbf{Bootstrap sampling units.} The cluster bootstrap of Section~\ref{sec:3.3} of the paper resampled groups of neighboring images. On DroneVehicle, a group was a block of 100 consecutive images. On VisDrone, there were 190 groups in total, comprising video sequences and blocks of 10 still images. On SeaDronesSee, there were 75 blocks, defined by consecutive ranges of 100 image identifiers.

\textbf{Link simulation details.} Row A of the block table lists the seven byte budgets. At each encoding resolution, the encoder used the highest JPEG or AVIF quality that fit the budget. The JPEG encoder inserted a restart marker after each row of 16 $\times$ 16-pixel blocks. Besides the whole-image and row-preserving receivers, we tested standard libjpeg decoding of damaged files. This decoder shifted surviving rows upward across gaps. All receivers discarded images with missing headers.

\textbf{Additional packet-loss results.} On DroneVehicle and VisDrone, the lower-budget streams were already below the break-even file size for a loss-free link. On these streams, ground AP50 was at least 0.19 below onboard AP50 in every loss and outage condition. On the largest streams, an image took 0.51~s to send at the 200~kB VisDrone target and 0.15~s (about 39 packets) at the 55.6~kB DroneVehicle target. Tables S1 to S3 give the intervals for all 19 burst-loss and outage conditions on each dataset's largest stream (blocks J and K). In the outage experiments (blocks E and K), outages lasted 2~s on average and occupied 10\%, 30\% or 50\% of the time. Outages are expressed as the share of time without a link, which is a different measure from the packet-loss rate. With whole-image reception on the largest streams, ground and onboard AP50 reached parity when the link was down 11\% of the time on VisDrone (95\% interval [9, 14]) and 2.6\% on DroneVehicle ([1.6, 3.7]). On SeaDronesSee, ground AP50 was already lower at 10\% outage, the lowest level tested.

\textbf{Onboard variant details.} The baseline onboard model ran at its training resolution. To emulate tighter computing constraints, we ran YOLO26n on clean test images at approximately two-thirds, one-half and one-third of the baseline input side length. We also ran the smallest input size on overlapping tiles and merged detections across tile boundaries. Separately, we evaluated TensorRT execution at FP16 and INT8 precision. FP16 TensorRT engines reproduced the PyTorch FP16 results (AP50 within 0.002), so Tables S4 to S6 omit their rows. We measured runtimes on an NVIDIA T4 data-center GPU. Tiling took 38~ms per SeaDronesSee image, compared with 3--11~ms for a single downscaled pass. Tables S4 to S6 give the results.

\roomfor{140pt}
{\footnotesize\setlength{\tabcolsep}{5pt}
\begin{longtable}{@{}llllrrrr@{}}
\caption{\supptitle{DroneVehicle: every link condition}\suppnote{The onboard path scores 0.702 AP50 on clean images. Loss and outage conditions are means of three channel seeds. Blocks J and K repeat blocks C and E on the 55.6~kB stream.}\label{tab:S1}}\\
\toprule
\hd[l]{\textbf{Id}} & \hd[l]{\textbf{Condition}} & \hd[l]{\textbf{Ground}\\\textbf{AP50}} & \hd[l]{\textbf{Ground $-$ onboard}\\\textbf{{}[95\% CI]}} & \hd[r]{\textbf{Control}\\\textbf{AP50}} & \hd[r]{\textbf{Model}\\\textbf{gain}} & \hd[r]{\textbf{Delivered}} & \hd[r]{\textbf{Mean}\\\textbf{kB}} \\
\midrule
\endfirsthead
\caption[]{\supptitle{(continued)}}\\
\toprule
\hd[l]{\textbf{Id}} & \hd[l]{\textbf{Condition}} & \hd[l]{\textbf{Ground}\\\textbf{AP50}} & \hd[l]{\textbf{Ground $-$ onboard}\\\textbf{{}[95\% CI]}} & \hd[r]{\textbf{Control}\\\textbf{AP50}} & \hd[r]{\textbf{Model}\\\textbf{gain}} & \hd[r]{\textbf{Delivered}} & \hd[r]{\textbf{Mean}\\\textbf{kB}} \\
\midrule
\endhead
\bottomrule
\endfoot
\blockrow{8}{A \textperiodcentered{} JPEG byte-budget ladder}
A01 & JPEG 55.6 kB, encoding resolution 1 & 0.722 & +0.019 [+0.011, +0.027] & 0.698 & +0.023 & 100.0\% & 54.34 \\
A02 & JPEG 27.8 kB, encoding resolution 1 & 0.674 & $-$0.028 [$-$0.037, $-$0.019] & 0.676 & $-$0.002 & 100.0\% & 27.41 \\
A03 & JPEG 27.8 kB, encoding resolution 0.667 & 0.655 & $-$0.048 [$-$0.068, $-$0.029] & 0.637 & +0.018 & 100.0\% & 27.09 \\
A04 & JPEG 13.9 kB, encoding resolution 1 & 0.509 & $-$0.193 [$-$0.208, $-$0.177] & 0.585 & $-$0.075 & 100.0\% & 13.57 \\
A05 & JPEG 13.9 kB, encoding resolution 0.667 & 0.586 & $-$0.117 [$-$0.137, $-$0.096] & 0.591 & $-$0.005 & 100.0\% & 13.71 \\
A06 & JPEG 13.9 kB, encoding resolution 0.5 & 0.581 & $-$0.121 [$-$0.141, $-$0.099] & 0.565 & +0.016 & 100.0\% & 13.61 \\
A07 & JPEG 6.95 kB, encoding resolution 0.667 & 0.417 & $-$0.285 [$-$0.304, $-$0.265] & 0.478 & $-$0.060 & 100.0\% & 6.81 \\
A08 & JPEG 6.95 kB, encoding resolution 0.5 & 0.473 & $-$0.230 [$-$0.248, $-$0.208] & 0.472 & +0.000 & 100.0\% & 6.85 \\
A09 & JPEG 6.95 kB, encoding resolution 0.333 & 0.453 & $-$0.250 [$-$0.269, $-$0.231] & 0.410 & +0.042 & 100.0\% & 6.79 \\
A10 & JPEG 3.34 kB, encoding resolution 0.667 & 0.062 & $-$0.641 [$-$0.660, $-$0.618] & 0.048 & +0.014 & 100.0\% & 3.52 \\
A11 & JPEG 3.34 kB, encoding resolution 0.5 & 0.207 & $-$0.495 [$-$0.511, $-$0.477] & 0.250 & $-$0.043 & 100.0\% & 3.25 \\
A12 & JPEG 3.34 kB, encoding resolution 0.333 & 0.292 & $-$0.411 [$-$0.428, $-$0.395] & 0.283 & +0.009 & 100.0\% & 3.29 \\
A13 & JPEG 1.67 kB, encoding resolution 0.5 & 0.030 & $-$0.673 [$-$0.690, $-$0.654] & 0.031 & $-$0.001 & 100.0\% & 2.22 \\
A14 & JPEG 1.67 kB, encoding resolution 0.333 & 0.040 & $-$0.662 [$-$0.677, $-$0.647] & 0.049 & $-$0.008 & 100.0\% & 1.63 \\
A15 & JPEG 0.834 kB, encoding resolution 0.5 & 0.030 & $-$0.673 [$-$0.690, $-$0.654] & 0.031 & $-$0.001 & 100.0\% & 2.22 \\
A16 & JPEG 0.834 kB, encoding resolution 0.333 & 0.007 & $-$0.695 [$-$0.711, $-$0.679] & 0.011 & $-$0.003 & 100.0\% & 1.40 \\
\blockrow{8}{B \textperiodcentered{} AVIF byte-budget ladder}
B01 & AVIF 55.6 kB, encoding resolution 1 & 0.724 & +0.022 [+0.015, +0.030] & 0.702 & +0.023 & 100.0\% & 53.93 \\
B02 & AVIF 27.8 kB, encoding resolution 1 & 0.713 & +0.010 [+0.000, +0.020] & 0.691 & +0.021 & 100.0\% & 26.78 \\
B03 & AVIF 27.8 kB, encoding resolution 0.667 & 0.662 & $-$0.040 [$-$0.060, $-$0.018] & 0.640 & +0.023 & 100.0\% & 26.96 \\
B04 & AVIF 13.9 kB, encoding resolution 1 & 0.676 & $-$0.026 [$-$0.039, $-$0.012] & 0.654 & +0.022 & 100.0\% & 13.20 \\
B05 & AVIF 13.9 kB, encoding resolution 0.667 & 0.631 & $-$0.072 [$-$0.093, $-$0.049] & 0.606 & +0.025 & 100.0\% & 13.45 \\
B06 & AVIF 13.9 kB, encoding resolution 0.5 & 0.609 & $-$0.094 [$-$0.116, $-$0.071] & 0.580 & +0.029 & 100.0\% & 13.44 \\
B07 & AVIF 6.95 kB, encoding resolution 0.667 & 0.574 & $-$0.129 [$-$0.149, $-$0.106] & 0.543 & +0.031 & 100.0\% & 6.67 \\
B08 & AVIF 6.95 kB, encoding resolution 0.5 & 0.560 & $-$0.143 [$-$0.164, $-$0.118] & 0.526 & +0.034 & 100.0\% & 6.70 \\
B09 & AVIF 6.95 kB, encoding resolution 0.333 & 0.509 & $-$0.193 [$-$0.213, $-$0.171] & 0.455 & +0.054 & 100.0\% & 6.73 \\
B10 & AVIF 3.34 kB, encoding resolution 0.667 & 0.465 & $-$0.237 [$-$0.256, $-$0.217] & 0.433 & +0.033 & 100.0\% & 3.20 \\
B11 & AVIF 3.34 kB, encoding resolution 0.5 & 0.458 & $-$0.244 [$-$0.263, $-$0.223] & 0.420 & +0.038 & 100.0\% & 3.21 \\
B12 & AVIF 3.34 kB, encoding resolution 0.333 & 0.427 & $-$0.275 [$-$0.295, $-$0.255] & 0.378 & +0.049 & 100.0\% & 3.23 \\
B13 & AVIF 1.67 kB, encoding resolution 0.5 & 0.282 & $-$0.420 [$-$0.438, $-$0.402] & 0.266 & +0.017 & 100.0\% & 1.61 \\
B14 & AVIF 1.67 kB, encoding resolution 0.333 & 0.272 & $-$0.431 [$-$0.447, $-$0.412] & 0.243 & +0.029 & 100.0\% & 1.62 \\
B15 & AVIF 0.834 kB, encoding resolution 0.5 & 0.125 & $-$0.578 [$-$0.595, $-$0.559] & 0.122 & +0.002 & 100.0\% & 0.95 \\
B16 & AVIF 0.834 kB, encoding resolution 0.333 & 0.087 & $-$0.615 [$-$0.631, $-$0.600] & 0.085 & +0.002 & 100.0\% & 0.81 \\
\blockrow{8}{C \textperiodcentered{} Burst packet loss: JPEG 13.9~kB, encoding resolution 1, 3~Mbit/s}
C01 & loss 1\% in 20 ms bursts, whole-image receiver & 0.495 $\pm$ 0.002 & $-$0.208 [$-$0.224, $-$0.192] & 0.567 & $-$0.072 & 97.2\% & 13.57 \\
C02 & loss 1\% in 20 ms bursts, row-preserving receiver & 0.503 $\pm$ 0.002 & $-$0.200 [$-$0.215, $-$0.184] & 0.577 & $-$0.074 & 99.0\% & 13.57 \\
C03 & loss 1\% in 200 ms bursts, whole-image receiver & 0.504 $\pm$ 0.001 & $-$0.198 [$-$0.214, $-$0.182] & 0.578 & $-$0.074 & 98.8\% & 13.57 \\
C04 & loss 1\% in 200 ms bursts, row-preserving receiver & 0.504 $\pm$ 0.000 & $-$0.198 [$-$0.213, $-$0.182] & 0.579 & $-$0.074 & 98.9\% & 13.57 \\
C05 & loss 5\% in 20 ms bursts, whole-image receiver & 0.450 $\pm$ 0.005 & $-$0.252 [$-$0.268, $-$0.237] & 0.515 & $-$0.065 & 87.6\% & 13.57 \\
C06 & loss 5\% in 20 ms bursts, row-preserving receiver & 0.471 $\pm$ 0.004 & $-$0.232 [$-$0.246, $-$0.216] & 0.538 & $-$0.067 & 95.0\% & 13.57 \\
C07 & loss 5\% in 200 ms bursts, whole-image receiver & 0.478 $\pm$ 0.003 & $-$0.224 [$-$0.239, $-$0.208] & 0.548 & $-$0.070 & 94.1\% & 13.57 \\
C08 & loss 5\% in 200 ms bursts, row-preserving receiver & 0.481 $\pm$ 0.003 & $-$0.221 [$-$0.237, $-$0.206] & 0.552 & $-$0.071 & 95.0\% & 13.57 \\
C09 & loss 10\% in 20 ms bursts, whole-image receiver & 0.390 $\pm$ 0.002 & $-$0.313 [$-$0.327, $-$0.298] & 0.447 & $-$0.057 & 76.1\% & 13.57 \\
C10 & loss 10\% in 20 ms bursts, row-preserving receiver & 0.428 $\pm$ 0.003 & $-$0.274 [$-$0.291, $-$0.258] & 0.492 & $-$0.064 & 90.2\% & 13.57 \\
C11 & loss 10\% in 200 ms bursts, whole-image receiver & 0.450 $\pm$ 0.002 & $-$0.253 [$-$0.268, $-$0.237] & 0.518 & $-$0.068 & 88.1\% & 13.57 \\
C12 & loss 10\% in 200 ms bursts, row-preserving receiver & 0.454 $\pm$ 0.004 & $-$0.249 [$-$0.265, $-$0.232] & 0.520 & $-$0.066 & 90.2\% & 13.57 \\
C13 & loss 20\% in 20 ms bursts, whole-image receiver & 0.278 $\pm$ 0.003 & $-$0.425 [$-$0.439, $-$0.410] & 0.320 & $-$0.042 & 54.8\% & 13.57 \\
C14 & loss 20\% in 20 ms bursts, row-preserving receiver & 0.356 $\pm$ 0.003 & $-$0.347 [$-$0.361, $-$0.332] & 0.407 & $-$0.051 & 79.8\% & 13.57 \\
C15 & loss 20\% in 200 ms bursts, whole-image receiver & 0.386 $\pm$ 0.002 & $-$0.317 [$-$0.333, $-$0.301] & 0.441 & $-$0.055 & 76.3\% & 13.57 \\
C16 & loss 20\% in 200 ms bursts, row-preserving receiver & 0.405 $\pm$ 0.003 & $-$0.298 [$-$0.313, $-$0.282] & 0.463 & $-$0.058 & 80.0\% & 13.57 \\
\blockrow{8}{E \textperiodcentered{} Link outages: JPEG 13.9~kB, encoding resolution 1, 3~Mbit/s, whole-image receiver}
E01 & outage 10\% (2 s) & 0.460 $\pm$ 0.005 & $-$0.243 [$-$0.258, $-$0.227] & 0.527 & $-$0.067 & 89.8\% & 13.57 \\
E02 & outage 30\% (2 s) & 0.351 $\pm$ 0.008 & $-$0.351 [$-$0.366, $-$0.335] & 0.404 & $-$0.053 & 69.0\% & 13.57 \\
E03 & outage 50\% (2 s) & 0.248 $\pm$ 0.005 & $-$0.455 [$-$0.470, $-$0.439] & 0.284 & $-$0.037 & 48.9\% & 13.57 \\
\blockrow{8}{I \textperiodcentered{} Reference}
I01 & clean canonical image, no link & 0.727 & +0.024 [+0.017, +0.032] & 0.702 & +0.024 & 100.0\% & -- \\
\blockrow{8}{J \textperiodcentered{} Burst packet loss: JPEG 55.6~kB, encoding resolution 1, 3~Mbit/s}
J01 & loss 1\% in 20 ms bursts, whole-image receiver & 0.670 $\pm$ 0.003 & $-$0.033 [$-$0.040, $-$0.025] & 0.649 & +0.021 & 92.7\% & 54.34 \\
J02 & loss 1\% in 20 ms bursts, row-preserving receiver & 0.707 $\pm$ 0.001 & +0.004 [$-$0.003, +0.011] & 0.683 & +0.024 & 99.0\% & 54.34 \\
J03 & loss 1\% in 200 ms bursts, whole-image receiver & 0.710 $\pm$ 0.003 & +0.007 [$-$0.001, +0.016] & 0.686 & +0.024 & 98.3\% & 54.34 \\
J04 & loss 1\% in 200 ms bursts, row-preserving receiver & 0.712 $\pm$ 0.002 & +0.009 [+0.002, +0.017] & 0.689 & +0.023 & 99.0\% & 54.34 \\
J05 & loss 5\% in 20 ms bursts, whole-image receiver & 0.485 $\pm$ 0.008 & $-$0.217 [$-$0.228, $-$0.205] & 0.470 & +0.015 & 67.5\% & 54.34 \\
J06 & loss 5\% in 20 ms bursts, row-preserving receiver & 0.641 $\pm$ 0.004 & $-$0.062 [$-$0.070, $-$0.054] & 0.622 & +0.019 & 95.2\% & 54.34 \\
J07 & loss 5\% in 200 ms bursts, whole-image receiver & 0.662 $\pm$ 0.006 & $-$0.041 [$-$0.051, $-$0.031] & 0.639 & +0.022 & 91.9\% & 54.34 \\
J08 & loss 5\% in 200 ms bursts, row-preserving receiver & 0.678 $\pm$ 0.001 & $-$0.025 [$-$0.033, $-$0.017] & 0.655 & +0.023 & 95.0\% & 54.34 \\
J09 & loss 10\% in 20 ms bursts, whole-image receiver & 0.314 $\pm$ 0.003 & $-$0.388 [$-$0.403, $-$0.374] & 0.304 & +0.010 & 43.3\% & 54.34 \\
J10 & loss 10\% in 20 ms bursts, row-preserving receiver & 0.566 $\pm$ 0.003 & $-$0.136 [$-$0.146, $-$0.128] & 0.549 & +0.017 & 89.9\% & 54.34 \\
J11 & loss 10\% in 200 ms bursts, whole-image receiver & 0.606 $\pm$ 0.005 & $-$0.097 [$-$0.108, $-$0.087] & 0.587 & +0.019 & 83.5\% & 54.34 \\
J12 & loss 10\% in 200 ms bursts, row-preserving receiver & 0.621 $\pm$ 0.005 & $-$0.082 [$-$0.091, $-$0.072] & 0.601 & +0.019 & 89.8\% & 54.34 \\
J13 & loss 20\% in 20 ms bursts, whole-image receiver & 0.119 $\pm$ 0.004 & $-$0.584 [$-$0.597, $-$0.569] & 0.115 & +0.004 & 15.6\% & 54.34 \\
J14 & loss 20\% in 20 ms bursts, row-preserving receiver & 0.423 $\pm$ 0.005 & $-$0.279 [$-$0.291, $-$0.268] & 0.410 & +0.013 & 79.8\% & 54.34 \\
J15 & loss 20\% in 200 ms bursts, whole-image receiver & 0.492 $\pm$ 0.010 & $-$0.211 [$-$0.223, $-$0.200] & 0.476 & +0.016 & 67.1\% & 54.34 \\
J16 & loss 20\% in 200 ms bursts, row-preserving receiver & 0.534 $\pm$ 0.012 & $-$0.168 [$-$0.179, $-$0.159] & 0.516 & +0.018 & 80.1\% & 54.34 \\
\blockrow{8}{K \textperiodcentered{} Link outages: JPEG 55.6~kB, encoding resolution 1, 3~Mbit/s, whole-image receiver}
K01 & outage 10\% (2 s) & 0.647 $\pm$ 0.001 & $-$0.055 [$-$0.065, $-$0.045] & 0.625 & +0.022 & 89.4\% & 54.34 \\
K02 & outage 30\% (2 s) & 0.487 $\pm$ 0.011 & $-$0.216 [$-$0.229, $-$0.203] & 0.471 & +0.015 & 67.8\% & 54.34 \\
K03 & outage 50\% (2 s) & 0.335 $\pm$ 0.002 & $-$0.368 [$-$0.382, $-$0.355] & 0.323 & +0.012 & 46.5\% & 54.34 \\
\end{longtable}}

\roomfor{140pt}
{\footnotesize\setlength{\tabcolsep}{5pt}
\begin{longtable}{@{}llllrrrr@{}}
\caption{\supptitle{VisDrone: every link condition}\suppnote{The onboard path scores 0.427 AP50 on clean images. Loss and outage conditions are means of three channel seeds. Blocks J and K repeat blocks C and E on the 200~kB stream.}\label{tab:S2}}\\
\toprule
\hd[l]{\textbf{Id}} & \hd[l]{\textbf{Condition}} & \hd[l]{\textbf{Ground}\\\textbf{AP50}} & \hd[l]{\textbf{Ground $-$ onboard}\\\textbf{{}[95\% CI]}} & \hd[r]{\textbf{Control}\\\textbf{AP50}} & \hd[r]{\textbf{Model}\\\textbf{gain}} & \hd[r]{\textbf{Delivered}} & \hd[r]{\textbf{Mean}\\\textbf{kB}} \\
\midrule
\endfirsthead
\caption[]{\supptitle{(continued)}}\\
\toprule
\hd[l]{\textbf{Id}} & \hd[l]{\textbf{Condition}} & \hd[l]{\textbf{Ground}\\\textbf{AP50}} & \hd[l]{\textbf{Ground $-$ onboard}\\\textbf{{}[95\% CI]}} & \hd[r]{\textbf{Control}\\\textbf{AP50}} & \hd[r]{\textbf{Model}\\\textbf{gain}} & \hd[r]{\textbf{Delivered}} & \hd[r]{\textbf{Mean}\\\textbf{kB}} \\
\midrule
\endhead
\bottomrule
\endfoot
\blockrow{8}{A \textperiodcentered{} JPEG byte-budget ladder}
A01 & JPEG 200 kB, encoding resolution 1 & 0.491 & +0.064 [+0.055, +0.073] & 0.409 & +0.081 & 100.0\% & 190.98 \\
A02 & JPEG 100 kB, encoding resolution 1 & 0.424 & $-$0.003 [$-$0.015, +0.009] & 0.359 & +0.066 & 100.0\% & 97.08 \\
A03 & JPEG 100 kB, encoding resolution 0.667 & 0.433 & +0.006 [$-$0.003, +0.015] & 0.365 & +0.068 & 100.0\% & 97.72 \\
A04 & JPEG 50 kB, encoding resolution 1 & 0.233 & $-$0.194 [$-$0.219, $-$0.172] & 0.218 & +0.014 & 100.0\% & 48.33 \\
A05 & JPEG 50 kB, encoding resolution 0.667 & 0.345 & $-$0.082 [$-$0.095, $-$0.068] & 0.304 & +0.041 & 100.0\% & 49.37 \\
A06 & JPEG 50 kB, encoding resolution 0.5 & 0.339 & $-$0.088 [$-$0.100, $-$0.075] & 0.300 & +0.038 & 100.0\% & 49.25 \\
A07 & JPEG 25 kB, encoding resolution 0.667 & 0.168 & $-$0.259 [$-$0.280, $-$0.239] & 0.168 & $-$0.000 & 100.0\% & 24.37 \\
A08 & JPEG 25 kB, encoding resolution 0.5 & 0.205 & $-$0.222 [$-$0.239, $-$0.206] & 0.202 & +0.003 & 100.0\% & 24.63 \\
A09 & JPEG 25 kB, encoding resolution 0.333 & 0.189 & $-$0.238 [$-$0.254, $-$0.223] & 0.192 & $-$0.003 & 100.0\% & 24.64 \\
A10 & JPEG 12 kB, encoding resolution 0.667 & 0.017 & $-$0.410 [$-$0.433, $-$0.389] & 0.027 & $-$0.010 & 100.0\% & 12.83 \\
A11 & JPEG 12 kB, encoding resolution 0.5 & 0.048 & $-$0.379 [$-$0.401, $-$0.360] & 0.075 & $-$0.028 & 100.0\% & 11.71 \\
A12 & JPEG 12 kB, encoding resolution 0.333 & 0.065 & $-$0.362 [$-$0.382, $-$0.343] & 0.100 & $-$0.035 & 100.0\% & 11.82 \\
A13 & JPEG 6 kB, encoding resolution 0.5 & 0.004 & $-$0.423 [$-$0.447, $-$0.400] & 0.010 & $-$0.006 & 100.0\% & 7.25 \\
A14 & JPEG 6 kB, encoding resolution 0.333 & 0.014 & $-$0.413 [$-$0.437, $-$0.391] & 0.031 & $-$0.017 & 100.0\% & 5.85 \\
A15 & JPEG 3 kB, encoding resolution 0.5 & 0.002 & $-$0.425 [$-$0.449, $-$0.403] & 0.007 & $-$0.005 & 100.0\% & 7.14 \\
A16 & JPEG 3 kB, encoding resolution 0.333 & 0.002 & $-$0.425 [$-$0.449, $-$0.402] & 0.005 & $-$0.002 & 100.0\% & 3.69 \\
\blockrow{8}{B \textperiodcentered{} AVIF byte-budget ladder}
B01 & AVIF 200 kB, encoding resolution 1 & 0.506 & +0.079 [+0.069, +0.088] & 0.422 & +0.084 & 100.0\% & 191.17 \\
B02 & AVIF 100 kB, encoding resolution 1 & 0.483 & +0.056 [+0.047, +0.065] & 0.404 & +0.079 & 100.0\% & 97.36 \\
B03 & AVIF 100 kB, encoding resolution 0.667 & 0.458 & +0.031 [+0.022, +0.040] & 0.382 & +0.076 & 100.0\% & 97.08 \\
B04 & AVIF 50 kB, encoding resolution 1 & 0.427 & +0.001 [$-$0.008, +0.010] & 0.363 & +0.065 & 100.0\% & 48.25 \\
B05 & AVIF 50 kB, encoding resolution 0.667 & 0.419 & $-$0.008 [$-$0.018, +0.001] & 0.353 & +0.066 & 100.0\% & 48.69 \\
B06 & AVIF 50 kB, encoding resolution 0.5 & 0.395 & $-$0.031 [$-$0.041, $-$0.021] & 0.336 & +0.059 & 100.0\% & 48.51 \\
B07 & AVIF 25 kB, encoding resolution 0.667 & 0.330 & $-$0.097 [$-$0.109, $-$0.085] & 0.293 & +0.037 & 100.0\% & 24.18 \\
B08 & AVIF 25 kB, encoding resolution 0.5 & 0.317 & $-$0.110 [$-$0.122, $-$0.098] & 0.282 & +0.034 & 100.0\% & 24.24 \\
B09 & AVIF 25 kB, encoding resolution 0.333 & 0.269 & $-$0.158 [$-$0.171, $-$0.144] & 0.252 & +0.017 & 100.0\% & 24.32 \\
B10 & AVIF 12 kB, encoding resolution 0.667 & 0.197 & $-$0.230 [$-$0.247, $-$0.214] & 0.194 & +0.003 & 100.0\% & 11.56 \\
B11 & AVIF 12 kB, encoding resolution 0.5 & 0.196 & $-$0.231 [$-$0.248, $-$0.215] & 0.196 & $-$0.000 & 100.0\% & 11.57 \\
B12 & AVIF 12 kB, encoding resolution 0.333 & 0.172 & $-$0.255 [$-$0.271, $-$0.239] & 0.184 & $-$0.011 & 100.0\% & 11.64 \\
B13 & AVIF 6 kB, encoding resolution 0.5 & 0.077 & $-$0.350 [$-$0.370, $-$0.332] & 0.101 & $-$0.024 & 100.0\% & 5.86 \\
B14 & AVIF 6 kB, encoding resolution 0.333 & 0.074 & $-$0.353 [$-$0.372, $-$0.334] & 0.101 & $-$0.027 & 100.0\% & 5.79 \\
B15 & AVIF 3 kB, encoding resolution 0.5 & 0.030 & $-$0.397 [$-$0.418, $-$0.377] & 0.044 & $-$0.013 & 100.0\% & 3.61 \\
B16 & AVIF 3 kB, encoding resolution 0.333 & 0.023 & $-$0.404 [$-$0.427, $-$0.384] & 0.035 & $-$0.012 & 100.0\% & 2.93 \\
\blockrow{8}{C \textperiodcentered{} Burst packet loss: JPEG 50~kB, encoding resolution 1, 3~Mbit/s}
C01 & loss 1\% in 20 ms bursts, whole-image receiver & 0.215 $\pm$ 0.002 & $-$0.212 [$-$0.235, $-$0.190] & 0.202 & +0.013 & 92.5\% & 48.33 \\
C02 & loss 1\% in 20 ms bursts, row-preserving receiver & 0.228 $\pm$ 0.001 & $-$0.199 [$-$0.223, $-$0.177] & 0.214 & +0.014 & 99.0\% & 48.33 \\
C03 & loss 1\% in 200 ms bursts, whole-image receiver & 0.229 $\pm$ 0.001 & $-$0.198 [$-$0.222, $-$0.176] & 0.215 & +0.014 & 98.3\% & 48.33 \\
C04 & loss 1\% in 200 ms bursts, row-preserving receiver & 0.230 $\pm$ 0.001 & $-$0.197 [$-$0.222, $-$0.175] & 0.215 & +0.014 & 98.9\% & 48.33 \\
C05 & loss 5\% in 20 ms bursts, whole-image receiver & 0.160 $\pm$ 0.004 & $-$0.267 [$-$0.287, $-$0.247] & 0.150 & +0.010 & 69.2\% & 48.33 \\
C06 & loss 5\% in 20 ms bursts, row-preserving receiver & 0.207 $\pm$ 0.003 & $-$0.220 [$-$0.242, $-$0.199] & 0.194 & +0.013 & 94.8\% & 48.33 \\
C07 & loss 5\% in 200 ms bursts, whole-image receiver & 0.215 $\pm$ 0.001 & $-$0.212 [$-$0.236, $-$0.191] & 0.201 & +0.013 & 92.1\% & 48.33 \\
C08 & loss 5\% in 200 ms bursts, row-preserving receiver & 0.218 $\pm$ 0.001 & $-$0.209 [$-$0.233, $-$0.187] & 0.204 & +0.014 & 94.6\% & 48.33 \\
C09 & loss 10\% in 20 ms bursts, whole-image receiver & 0.109 $\pm$ 0.005 & $-$0.318 [$-$0.339, $-$0.299] & 0.103 & +0.006 & 47.7\% & 48.33 \\
C10 & loss 10\% in 20 ms bursts, row-preserving receiver & 0.186 $\pm$ 0.002 & $-$0.241 [$-$0.262, $-$0.221] & 0.174 & +0.012 & 90.5\% & 48.33 \\
C11 & loss 10\% in 200 ms bursts, whole-image receiver & 0.197 $\pm$ 0.004 & $-$0.230 [$-$0.252, $-$0.209] & 0.185 & +0.012 & 84.1\% & 48.33 \\
C12 & loss 10\% in 200 ms bursts, row-preserving receiver & 0.204 $\pm$ 0.001 & $-$0.223 [$-$0.245, $-$0.202] & 0.192 & +0.013 & 90.4\% & 48.33 \\
C13 & loss 20\% in 20 ms bursts, whole-image receiver & 0.048 $\pm$ 0.002 & $-$0.379 [$-$0.402, $-$0.357] & 0.046 & +0.002 & 18.9\% & 48.33 \\
C14 & loss 20\% in 20 ms bursts, row-preserving receiver & 0.142 $\pm$ 0.002 & $-$0.285 [$-$0.305, $-$0.265] & 0.133 & +0.009 & 79.9\% & 48.33 \\
C15 & loss 20\% in 200 ms bursts, whole-image receiver & 0.156 $\pm$ 0.005 & $-$0.271 [$-$0.292, $-$0.250] & 0.146 & +0.010 & 67.9\% & 48.33 \\
C16 & loss 20\% in 200 ms bursts, row-preserving receiver & 0.174 $\pm$ 0.007 & $-$0.253 [$-$0.275, $-$0.233] & 0.163 & +0.011 & 79.3\% & 48.33 \\
\blockrow{8}{E \textperiodcentered{} Link outages: JPEG 50~kB, encoding resolution 1, 3~Mbit/s, whole-image receiver}
E01 & outage 10\% (2 s) & 0.212 $\pm$ 0.005 & $-$0.215 [$-$0.237, $-$0.194] & 0.199 & +0.013 & 90.8\% & 48.33 \\
E02 & outage 30\% (2 s) & 0.157 $\pm$ 0.007 & $-$0.270 [$-$0.292, $-$0.248] & 0.147 & +0.010 & 65.4\% & 48.33 \\
E03 & outage 50\% (2 s) & 0.116 $\pm$ 0.005 & $-$0.311 [$-$0.331, $-$0.290] & 0.110 & +0.006 & 48.6\% & 48.33 \\
\blockrow{8}{I \textperiodcentered{} Reference}
I01 & clean canonical image, no link & 0.510 & +0.083 [+0.073, +0.092] & 0.427 & +0.083 & 100.0\% & -- \\
\blockrow{8}{J \textperiodcentered{} Burst packet loss: JPEG 200~kB, encoding resolution 1, 3~Mbit/s}
J01 & loss 1\% in 20 ms bursts, whole-image receiver & 0.392 $\pm$ 0.003 & $-$0.035 [$-$0.046, $-$0.025] & 0.326 & +0.065 & 78.9\% & 190.98 \\
J02 & loss 1\% in 20 ms bursts, row-preserving receiver & 0.475 $\pm$ 0.001 & +0.048 [+0.040, +0.058] & 0.396 & +0.079 & 99.2\% & 190.98 \\
J03 & loss 1\% in 200 ms bursts, whole-image receiver & 0.475 $\pm$ 0.001 & +0.048 [+0.039, +0.058] & 0.397 & +0.078 & 96.5\% & 190.98 \\
J04 & loss 1\% in 200 ms bursts, row-preserving receiver & 0.483 $\pm$ 0.001 & +0.056 [+0.047, +0.065] & 0.403 & +0.080 & 98.9\% & 190.98 \\
J05 & loss 5\% in 20 ms bursts, whole-image receiver & 0.151 $\pm$ 0.007 & $-$0.276 [$-$0.294, $-$0.258] & 0.128 & +0.024 & 29.3\% & 190.98 \\
J06 & loss 5\% in 20 ms bursts, row-preserving receiver & 0.419 $\pm$ 0.005 & $-$0.008 [$-$0.019, +0.002] & 0.346 & +0.072 & 95.2\% & 190.98 \\
J07 & loss 5\% in 200 ms bursts, whole-image receiver & 0.409 $\pm$ 0.006 & $-$0.018 [$-$0.029, $-$0.006] & 0.341 & +0.068 & 84.4\% & 190.98 \\
J08 & loss 5\% in 200 ms bursts, row-preserving receiver & 0.444 $\pm$ 0.004 & +0.017 [+0.007, +0.028] & 0.371 & +0.073 & 94.7\% & 190.98 \\
J09 & loss 10\% in 20 ms bursts, whole-image receiver & 0.035 $\pm$ 0.003 & $-$0.392 [$-$0.413, $-$0.370] & 0.030 & +0.005 & 6.8\% & 190.98 \\
J10 & loss 10\% in 20 ms bursts, row-preserving receiver & 0.354 $\pm$ 0.006 & $-$0.073 [$-$0.085, $-$0.063] & 0.293 & +0.061 & 90.2\% & 190.98 \\
J11 & loss 10\% in 200 ms bursts, whole-image receiver & 0.332 $\pm$ 0.007 & $-$0.095 [$-$0.109, $-$0.080] & 0.278 & +0.054 & 68.0\% & 190.98 \\
J12 & loss 10\% in 200 ms bursts, row-preserving receiver & 0.410 $\pm$ 0.006 & $-$0.017 [$-$0.028, $-$0.006] & 0.342 & +0.068 & 89.7\% & 190.98 \\
J13 & loss 20\% in 20 ms bursts, whole-image receiver & 0.007 $\pm$ 0.003 & $-$0.420 [$-$0.445, $-$0.398] & 0.007 & +0.000 & 0.3\% & 190.98 \\
J14 & loss 20\% in 20 ms bursts, row-preserving receiver & 0.244 $\pm$ 0.004 & $-$0.183 [$-$0.197, $-$0.168] & 0.199 & +0.045 & 81.0\% & 190.98 \\
J15 & loss 20\% in 200 ms bursts, whole-image receiver & 0.207 $\pm$ 0.009 & $-$0.220 [$-$0.240, $-$0.201] & 0.173 & +0.034 & 41.5\% & 190.98 \\
J16 & loss 20\% in 200 ms bursts, row-preserving receiver & 0.323 $\pm$ 0.009 & $-$0.104 [$-$0.118, $-$0.088] & 0.269 & +0.055 & 80.2\% & 190.98 \\
\blockrow{8}{K \textperiodcentered{} Link outages: JPEG 200~kB, encoding resolution 1, 3~Mbit/s, whole-image receiver}
K01 & outage 10\% (2 s) & 0.435 $\pm$ 0.003 & +0.008 [$-$0.007, +0.024] & 0.362 & +0.073 & 87.3\% & 190.98 \\
K02 & outage 30\% (2 s) & 0.316 $\pm$ 0.007 & $-$0.110 [$-$0.128, $-$0.091] & 0.263 & +0.053 & 64.0\% & 190.98 \\
K03 & outage 50\% (2 s) & 0.194 $\pm$ 0.013 & $-$0.233 [$-$0.253, $-$0.212] & 0.162 & +0.032 & 39.6\% & 190.98 \\
\end{longtable}}

\roomfor{140pt}
{\footnotesize\setlength{\tabcolsep}{5pt}
\begin{longtable}{@{}llllrrrr@{}}
\caption{\supptitle{SeaDronesSee: every link condition}\suppnote{The onboard path scores 0.899 AP50 on clean images, over all 1,547 test images. Every condition used one channel seed. Blocks J and K repeat blocks C and E on the 1,430~kB stream, where one image is sent every 4~s. The interval of B03 has a lower bound of +0.0002, shown as +0.000 at three decimals, which makes it the only significant ground advantage in the table.}\label{tab:S3}}\\
\toprule
\hd[l]{\textbf{Id}} & \hd[l]{\textbf{Condition}} & \hd[l]{\textbf{Ground}\\\textbf{AP50}} & \hd[l]{\textbf{Ground $-$ onboard}\\\textbf{{}[95\% CI]}} & \hd[r]{\textbf{Control}\\\textbf{AP50}} & \hd[r]{\textbf{Model}\\\textbf{gain}} & \hd[r]{\textbf{Delivered}} & \hd[r]{\textbf{Mean}\\\textbf{kB}} \\
\midrule
\endfirsthead
\caption[]{\supptitle{(continued)}}\\
\toprule
\hd[l]{\textbf{Id}} & \hd[l]{\textbf{Condition}} & \hd[l]{\textbf{Ground}\\\textbf{AP50}} & \hd[l]{\textbf{Ground $-$ onboard}\\\textbf{{}[95\% CI]}} & \hd[r]{\textbf{Control}\\\textbf{AP50}} & \hd[r]{\textbf{Model}\\\textbf{gain}} & \hd[r]{\textbf{Delivered}} & \hd[r]{\textbf{Mean}\\\textbf{kB}} \\
\midrule
\endhead
\bottomrule
\endfoot
\blockrow{8}{A \textperiodcentered{} JPEG byte-budget ladder}
A01 & JPEG 1,430 kB, encoding resolution 1 & 0.907 & +0.008 [$-$0.002, +0.028] & 0.899 & +0.008 & 100.0\% & 987 \\
A02 & JPEG 715 kB, encoding resolution 1 & 0.909 & +0.010 [$-$0.001, +0.035] & 0.899 & +0.010 & 100.0\% & 599 \\
A03 & JPEG 715 kB, encoding resolution 0.667 & 0.909 & +0.010 [$-$0.001, +0.030] & 0.901 & +0.008 & 100.0\% & 571 \\
A04 & JPEG 357 kB, encoding resolution 1 & 0.885 & $-$0.015 [$-$0.081, +0.003] & 0.868 & +0.017 & 100.0\% & 327 \\
A05 & JPEG 357 kB, encoding resolution 0.667 & 0.905 & +0.006 [$-$0.011, +0.017] & 0.892 & +0.013 & 100.0\% & 318 \\
A06 & JPEG 357 kB, encoding resolution 0.5 & 0.900 & +0.001 [$-$0.012, +0.012] & 0.894 & +0.007 & 100.0\% & 300 \\
A07 & JPEG 179 kB, encoding resolution 0.667 & 0.864 & $-$0.036 [$-$0.112, $-$0.017] & 0.857 & +0.007 & 100.0\% & 173 \\
A08 & JPEG 179 kB, encoding resolution 0.5 & 0.868 & $-$0.031 [$-$0.075, $-$0.018] & 0.870 & $-$0.002 & 100.0\% & 164 \\
A09 & JPEG 179 kB, encoding resolution 0.333 & 0.850 & $-$0.049 [$-$0.084, $-$0.032] & 0.858 & $-$0.008 & 100.0\% & 148 \\
A10 & JPEG 85.8 kB, encoding resolution 0.667 & 0.679 & $-$0.220 [$-$0.319, $-$0.155] & 0.673 & +0.005 & 100.0\% & 92.0 \\
A11 & JPEG 85.8 kB, encoding resolution 0.5 & 0.717 & $-$0.183 [$-$0.264, $-$0.130] & 0.774 & $-$0.058 & 100.0\% & 84.0 \\
A12 & JPEG 85.8 kB, encoding resolution 0.333 & 0.736 & $-$0.163 [$-$0.212, $-$0.112] & 0.786 & $-$0.050 & 100.0\% & 79.1 \\
A13 & JPEG 42.9 kB, encoding resolution 0.5 & 0.510 & $-$0.389 [$-$0.513, $-$0.298] & 0.536 & $-$0.026 & 100.0\% & 47.4 \\
A14 & JPEG 42.9 kB, encoding resolution 0.333 & 0.585 & $-$0.314 [$-$0.411, $-$0.233] & 0.631 & $-$0.046 & 100.0\% & 41.8 \\
A15 & JPEG 21.4 kB, encoding resolution 0.5 & 0.281 & $-$0.618 [$-$0.721, $-$0.517] & 0.272 & +0.009 & 100.0\% & 38.7 \\
A16 & JPEG 21.4 kB, encoding resolution 0.333 & 0.420 & $-$0.479 [$-$0.593, $-$0.390] & 0.437 & $-$0.017 & 100.0\% & 23.1 \\
\blockrow{8}{B \textperiodcentered{} AVIF byte-budget ladder}
B01 & AVIF 1,430 kB, encoding resolution 1 & 0.908 & +0.009 [$-$0.002, +0.030] & 0.898 & +0.010 & 100.0\% & 1,032 \\
B02 & AVIF 715 kB, encoding resolution 1 & 0.908 & +0.009 [$-$0.003, +0.028] & 0.898 & +0.010 & 100.0\% & 652 \\
B03 & AVIF 715 kB, encoding resolution 0.667 & 0.909 & +0.009 [+0.000, +0.038] & 0.900 & +0.009 & 100.0\% & 609 \\
B04 & AVIF 357 kB, encoding resolution 1 & 0.909 & +0.010 [$-$0.000, +0.040] & 0.899 & +0.010 & 100.0\% & 328 \\
B05 & AVIF 357 kB, encoding resolution 0.667 & 0.908 & +0.009 [$-$0.000, +0.035] & 0.898 & +0.010 & 100.0\% & 337 \\
B06 & AVIF 357 kB, encoding resolution 0.5 & 0.904 & +0.004 [$-$0.008, +0.020] & 0.898 & +0.006 & 100.0\% & 315 \\
B07 & AVIF 179 kB, encoding resolution 0.667 & 0.906 & +0.007 [$-$0.003, +0.032] & 0.896 & +0.010 & 100.0\% & 172 \\
B08 & AVIF 179 kB, encoding resolution 0.5 & 0.904 & +0.005 [$-$0.005, +0.024] & 0.892 & +0.012 & 100.0\% & 167 \\
B09 & AVIF 179 kB, encoding resolution 0.333 & 0.881 & $-$0.018 [$-$0.032, $-$0.005] & 0.879 & +0.002 & 100.0\% & 160 \\
B10 & AVIF 85.8 kB, encoding resolution 0.667 & 0.886 & $-$0.013 [$-$0.028, +0.001] & 0.884 & +0.002 & 100.0\% & 82.4 \\
B11 & AVIF 85.8 kB, encoding resolution 0.5 & 0.880 & $-$0.019 [$-$0.040, $-$0.003] & 0.884 & $-$0.004 & 100.0\% & 82.7 \\
B12 & AVIF 85.8 kB, encoding resolution 0.333 & 0.864 & $-$0.035 [$-$0.064, $-$0.018] & 0.867 & $-$0.002 & 100.0\% & 81.7 \\
B13 & AVIF 42.9 kB, encoding resolution 0.5 & 0.834 & $-$0.066 [$-$0.102, $-$0.039] & 0.850 & $-$0.016 & 100.0\% & 41.1 \\
B14 & AVIF 42.9 kB, encoding resolution 0.333 & 0.810 & $-$0.090 [$-$0.131, $-$0.060] & 0.831 & $-$0.021 & 100.0\% & 41.2 \\
B15 & AVIF 21.4 kB, encoding resolution 0.5 & 0.748 & $-$0.151 [$-$0.226, $-$0.098] & 0.797 & $-$0.049 & 100.0\% & 20.6 \\
B16 & AVIF 21.4 kB, encoding resolution 0.333 & 0.732 & $-$0.167 [$-$0.234, $-$0.111] & 0.786 & $-$0.054 & 100.0\% & 20.6 \\
\blockrow{8}{C \textperiodcentered{} Burst packet loss: JPEG 357~kB, encoding resolution 1, 3~Mbit/s}
C01 & loss 1\% in 20 ms bursts, whole-image receiver & 0.588 & $-$0.311 [$-$0.359, $-$0.289] & 0.578 & +0.009 & 65.3\% & 327 \\
C02 & loss 1\% in 20 ms bursts, row-preserving receiver & 0.856 & $-$0.043 [$-$0.106, $-$0.025] & 0.843 & +0.013 & 98.8\% & 327 \\
C03 & loss 1\% in 200 ms bursts, whole-image receiver & 0.844 & $-$0.055 [$-$0.115, $-$0.037] & 0.829 & +0.016 & 94.7\% & 327 \\
C04 & loss 1\% in 200 ms bursts, row-preserving receiver & 0.872 & $-$0.027 [$-$0.091, $-$0.008] & 0.856 & +0.016 & 99.2\% & 327 \\
C05 & loss 5\% in 20 ms bursts, whole-image receiver & 0.118 & $-$0.781 [$-$0.815, $-$0.723] & 0.117 & +0.001 & 13.8\% & 327 \\
C06 & loss 5\% in 20 ms bursts, row-preserving receiver & 0.765 & $-$0.134 [$-$0.195, $-$0.104] & 0.753 & +0.011 & 95.8\% & 327 \\
C07 & loss 5\% in 200 ms bursts, whole-image receiver & 0.656 & $-$0.243 [$-$0.308, $-$0.204] & 0.644 & +0.012 & 76.1\% & 327 \\
C08 & loss 5\% in 200 ms bursts, row-preserving receiver & 0.789 & $-$0.110 [$-$0.175, $-$0.089] & 0.775 & +0.014 & 94.5\% & 327 \\
C09 & loss 10\% in 20 ms bursts, whole-image receiver & 0.011 & $-$0.888 [$-$0.916, $-$0.831] & 0.011 & +0.000 & 1.2\% & 327 \\
C10 & loss 10\% in 20 ms bursts, row-preserving receiver & 0.661 & $-$0.238 [$-$0.296, $-$0.191] & 0.646 & +0.015 & 90.4\% & 327 \\
C11 & loss 10\% in 200 ms bursts, whole-image receiver & 0.475 & $-$0.424 [$-$0.458, $-$0.388] & 0.468 & +0.007 & 54.4\% & 327 \\
C12 & loss 10\% in 200 ms bursts, row-preserving receiver & 0.733 & $-$0.166 [$-$0.249, $-$0.134] & 0.717 & +0.016 & 90.2\% & 327 \\
C13 & loss 20\% in 20 ms bursts, whole-image receiver & 0.002 & $-$0.897 [$-$0.930, $-$0.839] & 0.002 & +0.000 & 0.1\% & 327 \\
C14 & loss 20\% in 20 ms bursts, row-preserving receiver & 0.440 & $-$0.459 [$-$0.515, $-$0.418] & 0.431 & +0.009 & 79.3\% & 327 \\
C15 & loss 20\% in 200 ms bursts, whole-image receiver & 0.227 & $-$0.672 [$-$0.707, $-$0.612] & 0.223 & +0.004 & 27.5\% & 327 \\
C16 & loss 20\% in 200 ms bursts, row-preserving receiver & 0.554 & $-$0.345 [$-$0.390, $-$0.313] & 0.547 & +0.007 & 79.4\% & 327 \\
\blockrow{8}{E \textperiodcentered{} Link outages: JPEG 357~kB, encoding resolution 1, 3~Mbit/s, whole-image receiver}
E01 & outage 10\% (2 s) & 0.793 & $-$0.106 [$-$0.160, $-$0.085] & 0.778 & +0.014 & 87.8\% & 327 \\
E02 & outage 30\% (2 s) & 0.450 & $-$0.449 [$-$0.509, $-$0.395] & 0.442 & +0.009 & 50.9\% & 327 \\
E03 & outage 50\% (2 s) & 0.280 & $-$0.619 [$-$0.682, $-$0.567] & 0.273 & +0.007 & 32.5\% & 327 \\
\blockrow{8}{I \textperiodcentered{} Reference}
I01 & clean canonical image, no link & 0.909 & +0.010 [$-$0.001, +0.042] & 0.899 & +0.010 & 100.0\% & -- \\
\blockrow{8}{J \textperiodcentered{} Burst packet loss: JPEG 1,430~kB, encoding resolution 1, 3~Mbit/s}
J01 & loss 1\% in 20 ms bursts, whole-image receiver & 0.286 & $-$0.613 [$-$0.657, $-$0.539] & 0.285 & +0.002 & 34.7\% & 987 \\
J02 & loss 1\% in 20 ms bursts, row-preserving receiver & 0.865 & $-$0.034 [$-$0.049, $-$0.016] & 0.857 & +0.008 & 99.2\% & 987 \\
J03 & loss 1\% in 200 ms bursts, whole-image receiver & 0.781 & $-$0.118 [$-$0.140, $-$0.085] & 0.777 & +0.004 & 87.4\% & 987 \\
J04 & loss 1\% in 200 ms bursts, row-preserving receiver & 0.885 & $-$0.014 [$-$0.023, +0.009] & 0.878 & +0.007 & 99.2\% & 987 \\
J05 & loss 5\% in 20 ms bursts, whole-image receiver & 0.029 & $-$0.870 [$-$0.906, $-$0.796] & 0.027 & +0.002 & 5.3\% & 987 \\
J06 & loss 5\% in 20 ms bursts, row-preserving receiver & 0.726 & $-$0.173 [$-$0.191, $-$0.142] & 0.727 & $-$0.001 & 94.1\% & 987 \\
J07 & loss 5\% in 200 ms bursts, whole-image receiver & 0.448 & $-$0.451 [$-$0.486, $-$0.377] & 0.444 & +0.004 & 51.4\% & 987 \\
J08 & loss 5\% in 200 ms bursts, row-preserving receiver & 0.812 & $-$0.087 [$-$0.106, $-$0.068] & 0.813 & $-$0.001 & 94.6\% & 987 \\
J09 & loss 10\% in 20 ms bursts, whole-image receiver & 0.006 & $-$0.893 [$-$0.927, $-$0.838] & 0.006 & +0.000 & 0.6\% & 987 \\
J10 & loss 10\% in 20 ms bursts, row-preserving receiver & 0.555 & $-$0.344 [$-$0.371, $-$0.299] & 0.544 & +0.011 & 88.8\% & 987 \\
J11 & loss 10\% in 200 ms bursts, whole-image receiver & 0.212 & $-$0.687 [$-$0.720, $-$0.633] & 0.209 & +0.003 & 24.8\% & 987 \\
J12 & loss 10\% in 200 ms bursts, row-preserving receiver & 0.712 & $-$0.187 [$-$0.214, $-$0.154] & 0.706 & +0.006 & 88.3\% & 987 \\
J13 & loss 20\% in 20 ms bursts, whole-image receiver & 0.000 & $-$0.899 [$-$0.931, $-$0.840] & 0.000 & +0.000 & 0.0\% & 987 \\
J14 & loss 20\% in 20 ms bursts, row-preserving receiver & 0.324 & $-$0.575 [$-$0.602, $-$0.534] & 0.317 & +0.007 & 81.4\% & 987 \\
J15 & loss 20\% in 200 ms bursts, whole-image receiver & 0.066 & $-$0.833 [$-$0.860, $-$0.779] & 0.066 & +0.000 & 9.1\% & 987 \\
J16 & loss 20\% in 200 ms bursts, row-preserving receiver & 0.577 & $-$0.322 [$-$0.348, $-$0.287] & 0.574 & +0.004 & 82.0\% & 987 \\
\blockrow{8}{K \textperiodcentered{} Link outages: JPEG 1,430~kB, encoding resolution 1, 3~Mbit/s, whole-image receiver}
K01 & outage 10\% (2 s) & 0.707 & $-$0.193 [$-$0.235, $-$0.147] & 0.700 & +0.007 & 78.8\% & 987 \\
K02 & outage 30\% (2 s) & 0.383 & $-$0.516 [$-$0.544, $-$0.472] & 0.378 & +0.005 & 42.0\% & 987 \\
K03 & outage 50\% (2 s) & 0.162 & $-$0.737 [$-$0.766, $-$0.693] & 0.162 & +0.000 & 16.4\% & 987 \\
\end{longtable}}

\roomfor{190pt}
{\scriptsize\setlength{\tabcolsep}{4pt}
\begin{longtable}{@{}llrllll@{}}
\caption{\supptitle{DroneVehicle: every onboard variant}\suppnote{The baseline is YOLO26n at 640~px. The ground model scores 0.727 AP50 on clean images.}\label{tab:S4}}\\
\toprule
\hd[l]{\textbf{Onboard variant}} & \hd[l]{\textbf{AP50}\\\textbf{{}[95\% CI]}} & \hd[r]{\textbf{AP50-95}} & \hd[l]{\textbf{Change from}\\\textbf{baseline [95\% CI]}} & \hd[l]{\textbf{JPEG break-even}\\\textbf{{}[95\% CI]}} & \hd[l]{\textbf{AVIF break-even}\\\textbf{{}[95\% CI]}} & \hd[l]{\textbf{Ground clean $-$}\\\textbf{onboard [95\% CI]}} \\
\midrule
\endfirsthead
\caption[]{\supptitle{(continued)}}\\
\toprule
\hd[l]{\textbf{Onboard variant}} & \hd[l]{\textbf{AP50}\\\textbf{{}[95\% CI]}} & \hd[r]{\textbf{AP50-95}} & \hd[l]{\textbf{Change from}\\\textbf{baseline [95\% CI]}} & \hd[l]{\textbf{JPEG break-even}\\\textbf{{}[95\% CI]}} & \hd[l]{\textbf{AVIF break-even}\\\textbf{{}[95\% CI]}} & \hd[l]{\textbf{Ground clean $-$}\\\textbf{onboard [95\% CI]}} \\
\midrule
\endhead
\bottomrule
\endfoot
640 px, PyTorch FP16 & 0.702 [0.687, 0.718] & 0.434 & --- & 41 kB [37, 46] & 22 kB [18, 27] & +0.024 [+0.017, +0.032] \\*
448 px, PyTorch FP16 & 0.692 [0.674, 0.706] & 0.417 & $-$0.011 [$-$0.019, $-$0.005] & 35 kB [30, 40] & 18 kB [14, 21] & +0.035 [+0.025, +0.047] \\*
320 px, PyTorch FP16 & 0.603 [0.587, 0.616] & 0.333 & $-$0.100 [$-$0.113, $-$0.088] & 16 kB [14, 17] & 8.1 kB [7.4, 8.6] & +0.124 [+0.110, +0.141] \\*
224 px, PyTorch FP16 & 0.419 [0.405, 0.435] & 0.193 & $-$0.283 [$-$0.300, $-$0.266] & 5.5 kB [5.2, 5.8] & 2.7 kB [2.6, 2.8] & +0.308 [+0.287, +0.327] \\*
224 px tiles at 640 px, PyTorch FP16 & 0.655 [0.640, 0.670] & 0.362 & $-$0.047 [$-$0.055, $-$0.040] & 24 kB [21, 26] & 11 kB [10, 13] & +0.072 [+0.062, +0.081] \\*
640 px, TensorRT INT8 & 0.689 [0.674, 0.703] & 0.420 & $-$0.013 [$-$0.017, $-$0.010] & 34 kB [30, 38] & 17 kB [13, 21] & +0.037 [+0.031, +0.045] \\*
448 px, TensorRT INT8 & 0.679 [0.661, 0.694] & 0.403 & $-$0.024 [$-$0.034, $-$0.015] & 29 kB [26, 34] & 14 kB [13, 16] & +0.048 [+0.036, +0.063] \\*
320 px, TensorRT INT8 & 0.590 [0.573, 0.605] & 0.324 & $-$0.113 [$-$0.126, $-$0.100] & 14 kB [13, 15] & 7.4 kB [6.7, 7.9] & +0.137 [+0.121, +0.154] \\*
224 px, TensorRT INT8 & 0.403 [0.389, 0.419] & 0.184 & $-$0.300 [$-$0.316, $-$0.282] & 5.2 kB [4.9, 5.5] & 2.5 kB [2.4, 2.7] & +0.324 [+0.302, +0.343] \\*
224 px tiles at 640 px, TensorRT INT8 & 0.639 [0.626, 0.653] & 0.352 & $-$0.063 [$-$0.072, $-$0.056] & 21 kB [19, 23] & 10 kB [9.1, 11] & +0.088 [+0.078, +0.097] \\
\end{longtable}}

\roomfor{190pt}
{\scriptsize\setlength{\tabcolsep}{4pt}
\begin{longtable}{@{}llrllll@{}}
\caption{\supptitle{VisDrone: every onboard variant}\suppnote{The baseline is YOLO26n at 1920~px. The ground model scores 0.510 AP50 on clean images.}\label{tab:S5}}\\
\toprule
\hd[l]{\textbf{Onboard variant}} & \hd[l]{\textbf{AP50}\\\textbf{{}[95\% CI]}} & \hd[r]{\textbf{AP50-95}} & \hd[l]{\textbf{Change from}\\\textbf{baseline [95\% CI]}} & \hd[l]{\textbf{JPEG break-even}\\\textbf{{}[95\% CI]}} & \hd[l]{\textbf{AVIF break-even}\\\textbf{{}[95\% CI]}} & \hd[l]{\textbf{Ground clean $-$}\\\textbf{onboard [95\% CI]}} \\
\midrule
\endfirsthead
\caption[]{\supptitle{(continued)}}\\
\toprule
\hd[l]{\textbf{Onboard variant}} & \hd[l]{\textbf{AP50}\\\textbf{{}[95\% CI]}} & \hd[r]{\textbf{AP50-95}} & \hd[l]{\textbf{Change from}\\\textbf{baseline [95\% CI]}} & \hd[l]{\textbf{JPEG break-even}\\\textbf{{}[95\% CI]}} & \hd[l]{\textbf{AVIF break-even}\\\textbf{{}[95\% CI]}} & \hd[l]{\textbf{Ground clean $-$}\\\textbf{onboard [95\% CI]}} \\
\midrule
\endhead
\bottomrule
\endfoot
1920 px, PyTorch FP16 & 0.427 [0.404, 0.451] & 0.246 & --- & 93 kB [87, 101] & 48 kB [45, 53] & +0.083 [+0.073, +0.093] \\*
1280 px, PyTorch FP16 & 0.363 [0.339, 0.386] & 0.208 & $-$0.064 [$-$0.071, $-$0.056] & 57 kB [52, 61] & 31 kB [29, 33] & +0.147 [+0.132, +0.161] \\*
960 px, PyTorch FP16 & 0.294 [0.271, 0.317] & 0.165 & $-$0.132 [$-$0.144, $-$0.122] & 38 kB [36, 40] & 20 kB [19, 21] & +0.216 [+0.199, +0.233] \\*
640 px, PyTorch FP16 & 0.191 [0.172, 0.211] & 0.103 & $-$0.236 [$-$0.250, $-$0.222] & 23 kB [22, 24] & 11 kB [11, 12] & +0.319 [+0.301, +0.338] \\*
640 px tiles at 1920 px, PyTorch FP16 & 0.412 [0.389, 0.436] & 0.236 & $-$0.015 [$-$0.018, $-$0.010] & 83 kB [77, 89] & 43 kB [41, 46] & +0.098 [+0.088, +0.107] \\*
1920 px, TensorRT INT8 & 0.406 [0.384, 0.430] & 0.227 & $-$0.020 [$-$0.025, $-$0.016] & 80 kB [73, 86] & 42 kB [39, 45] & +0.103 [+0.093, +0.114] \\*
1280 px, TensorRT INT8 & 0.346 [0.323, 0.369] & 0.194 & $-$0.081 [$-$0.089, $-$0.072] & 50 kB [47, 54] & 27 kB [25, 29] & +0.164 [+0.149, +0.179] \\*
960 px, TensorRT INT8 & 0.281 [0.259, 0.303] & 0.156 & $-$0.146 [$-$0.159, $-$0.134] & 36 kB [34, 38] & 18 kB [17, 19] & +0.229 [+0.212, +0.248] \\*
640 px, TensorRT INT8 & 0.178 [0.160, 0.197] & 0.095 & $-$0.249 [$-$0.264, $-$0.234] & 21 kB [20, 23] & 10 kB [9.8, 11] & +0.332 [+0.313, +0.351] \\*
640 px tiles at 1920 px, TensorRT INT8 & 0.396 [0.373, 0.419] & 0.221 & $-$0.031 [$-$0.037, $-$0.025] & 73 kB [68, 79] & 39 kB [36, 41] & +0.114 [+0.103, +0.125] \\
\end{longtable}}

\roomfor{205pt}
{\scriptsize\setlength{\tabcolsep}{4pt}
\begin{longtable}{@{}llrllll@{}}
\caption{\supptitle{SeaDronesSee: every onboard variant}\suppnote{The baseline is YOLO26n on the whole native image. The ground model scores 0.909 AP50 on clean images. The baseline break-evens come from the onboard-constraint run and differ slightly from those in Table~\ref{tab:3} of the paper (286~kB [236, 493] for JPEG and 134~kB [81, 238] for AVIF), which come from the link run.}\label{tab:S6}}\\
\toprule
\hd[l]{\textbf{Onboard variant}} & \hd[l]{\textbf{AP50}\\\textbf{{}[95\% CI]}} & \hd[r]{\textbf{AP50-95}} & \hd[l]{\textbf{Change from}\\\textbf{baseline [95\% CI]}} & \hd[l]{\textbf{JPEG break-even}\\\textbf{{}[95\% CI]}} & \hd[l]{\textbf{AVIF break-even}\\\textbf{{}[95\% CI]}} & \hd[l]{\textbf{Ground clean $-$}\\\textbf{onboard [95\% CI]}} \\
\midrule
\endfirsthead
\caption[]{\supptitle{(continued)}}\\
\toprule
\hd[l]{\textbf{Onboard variant}} & \hd[l]{\textbf{AP50}\\\textbf{{}[95\% CI]}} & \hd[r]{\textbf{AP50-95}} & \hd[l]{\textbf{Change from}\\\textbf{baseline [95\% CI]}} & \hd[l]{\textbf{JPEG break-even}\\\textbf{{}[95\% CI]}} & \hd[l]{\textbf{AVIF break-even}\\\textbf{{}[95\% CI]}} & \hd[l]{\textbf{Ground clean $-$}\\\textbf{onboard [95\% CI]}} \\
\midrule
\endhead
\bottomrule
\endfoot
native, PyTorch FP16 & 0.899 [0.840, 0.931] & 0.549 & --- & 285 kB [236, 487] & 133 kB [81, 236] & +0.010 [$-$0.001, +0.042] \\*
2560 px, PyTorch FP16 & 0.873 [0.773, 0.910] & 0.519 & $-$0.026 [$-$0.072, $-$0.014] & 180 kB [152, 223] & 70 kB [45, 90] & +0.036 [+0.020, +0.109] \\*
1920 px, PyTorch FP16 & 0.818 [0.738, 0.889] & 0.472 & $-$0.081 [$-$0.119, $-$0.037] & 124 kB [94, 163] & 36 kB [24, 65] & +0.092 [+0.045, +0.143] \\*
1280 px, PyTorch FP16 & 0.675 [0.607, 0.790] & 0.366 & $-$0.225 [$-$0.274, $-$0.129] & 61 kB [53, 83] & below 21 kB & +0.235 [+0.143, +0.286] \\*
1280 px tiles, PyTorch FP16 & 0.902 [0.830, 0.932] & 0.561 & +0.003 [$-$0.013, +0.011] & 303 kB [240, 550] & 150 kB [78, 302] & +0.007 [$-$0.003, +0.053] \\*
native, TensorRT INT8 & 0.899 [0.846, 0.934] & 0.554 & $-$0.000 [$-$0.005, +0.011] & 285 kB [225, 542] & 133 kB [79, 267] & +0.010 [$-$0.006, +0.036] \\*
2560 px, TensorRT INT8 & 0.880 [0.778, 0.918] & 0.528 & $-$0.019 [$-$0.066, $-$0.003] & 204 kB [156, 279] & 77 kB [49, 125] & +0.029 [+0.008, +0.107] \\*
1920 px, TensorRT INT8 & 0.842 [0.747, 0.902] & 0.480 & $-$0.057 [$-$0.100, $-$0.020] & 142 kB [109, 203] & 46 kB [29, 78] & +0.068 [+0.026, +0.133] \\*
1280 px, TensorRT INT8 & 0.691 [0.602, 0.811] & 0.375 & $-$0.208 [$-$0.275, $-$0.112] & 65 kB [56, 94] & below 21 kB & +0.219 [+0.125, +0.284] \\*
1280 px tiles, TensorRT INT8 & 0.899 [0.818, 0.933] & 0.556 & +0.000 [$-$0.023, +0.009] & 286 kB [218, 498] & 133 kB [70, 254] & +0.010 [$-$0.007, +0.062] \\
\end{longtable}}

\roomfor{360pt}
The difference in AP50 between the ground and onboard paths is the sum of two terms, where $A$ denotes AP50.
\begin{equation}
A_{\mathrm{ground}} - A_{\mathrm{onboard}} = \underbrace{\left(A_{\mathrm{control}} - A_{\mathrm{onboard}}\right)}_{\text{link damage}} + \underbrace{\left(A_{\mathrm{ground}} - A_{\mathrm{control}}\right)}_{\text{model gain}}
\end{equation}

The comparison can also be made in the reverse order: first the difference between the two models on clean images, then the effect of transmission on YOLO26x. Both orders give the same overall difference in AP50, but the size of each term depends on the order unless transmission affects both models equally. The \textit{interaction}, the model gain on received images minus the model gain on clean images, measures that dependence. A negative interaction means that transmission reduces YOLO26x's AP50 more than YOLO26n's, so link damage measured with YOLO26n understates the accuracy loss of the ground model.

\roomfor{190pt}
{\footnotesize\setlength{\tabcolsep}{6pt}
\begin{longtable}{@{}lrrrrr@{}}
\caption{\supptitle{Link damage and model gain under both orderings}\suppnote{Six JPEG conditions, including the DroneVehicle reversal reported in Section~\ref{sec:4.1} of the paper. Link damage is the control AP50 minus the onboard AP50 on clean images, and model gain is the column of Tables S1 to S3. Damage to the large model is the ground AP50 on delivered images minus the ground AP50 on clean images, and clean model gain is the ground AP50 minus the onboard AP50 on the original images (Table~\ref{tab:2} of the paper). The interaction is model gain minus clean model gain. The values are recomputed from the rounded entries of Tables S1 to S3, so sums can differ by 0.001.}\label{tab:S7}}\\
\toprule
\hd[l]{\textbf{Condition (JPEG)}} & \hd[r]{\textbf{Link}\\\textbf{damage}} & \hd[r]{\textbf{Model}\\\textbf{gain}} & \hd[r]{\textbf{Damage to the}\\\textbf{large model}} & \hd[r]{\textbf{Clean model}\\\textbf{gain}} & \hd[r]{\textbf{Interaction}} \\
\midrule
\endfirsthead
\caption[]{\supptitle{(continued)}}\\
\toprule
\hd[l]{\textbf{Condition (JPEG)}} & \hd[r]{\textbf{Link}\\\textbf{damage}} & \hd[r]{\textbf{Model}\\\textbf{gain}} & \hd[r]{\textbf{Damage to the}\\\textbf{large model}} & \hd[r]{\textbf{Clean model}\\\textbf{gain}} & \hd[r]{\textbf{Interaction}} \\
\midrule
\endhead
\bottomrule
\endfoot
VisDrone 200 kB, encoding resolution 1 & $-$0.018 & +0.081 & $-$0.019 & +0.083 & $-$0.002 \\*
VisDrone 50 kB, encoding resolution 0.667 & $-$0.123 & +0.041 & $-$0.165 & +0.083 & $-$0.042 \\*
VisDrone 25 kB, encoding resolution 0.5 & $-$0.225 & +0.003 & $-$0.305 & +0.083 & $-$0.080 \\*
VisDrone 12 kB, encoding resolution 0.333 & $-$0.327 & $-$0.035 & $-$0.445 & +0.083 & $-$0.118 \\*
DroneVehicle 13.9 kB, encoding resolution 1 & $-$0.117 & $-$0.075 & $-$0.218 & +0.024 & $-$0.099 \\*
SeaDronesSee 85.8 kB, encoding resolution 0.5 & $-$0.125 & $-$0.058 & $-$0.192 & +0.010 & $-$0.068 \\
\end{longtable}}

\textbf{Note on Table S7: budget sequence and order of comparison.} On VisDrone, the two models changed rank as the JPEG budget fell: model gain went from +0.081 at 200~kB to $-$0.035 at 12~kB, where YOLO26n scored 0.100 AP50 and YOLO26x 0.065. Reversing the order of comparison changed the estimated components by at most 0.002 AP50 on VisDrone at 200~kB. In the other five conditions, compression cost the larger model 0.042--0.118 AP50 more than it cost the smaller model.

\textbf{Note on Table S7: codec and encoding resolution.} Both codec and encoding resolution affected the comparison (Tables S1 and S2). On the full-resolution 13.9~kB DroneVehicle JPEG stream, model gain ranged from $-$0.07 to $-$0.04 across loss conditions. In the AVIF comparison, model gain remained positive and reached 0.05. At the same 13.9~kB JPEG target on DroneVehicle, model gain changed from $-$0.075 at full resolution to $-$0.005 at two-thirds side length and +0.016 at half side length. On VisDrone at 12~kB, model gain fell as JPEG encoding resolution decreased ($-$0.010, $-$0.028 and $-$0.035). On SeaDronesSee, model gain reached at most 0.017 and fell to $-$0.058 at 86~kB.

\roomfor{100pt}
{\footnotesize\setlength{\tabcolsep}{6pt}
\begin{longtable}{@{}lrrr@{}}
\caption{\supptitle{AP50--95 of both models on the original images}\suppnote{Both models ran on the original test images, without transmission. The values are point estimates. Table~\ref{tab:2} of the paper gives the corresponding AP50 values.}\label{tab:S8}}\\
\toprule
\hd[l]{\textbf{Measure}} & \hd[r]{\textbf{DroneVehicle}} & \hd[r]{\textbf{VisDrone}} & \hd[r]{\textbf{SeaDronesSee}} \\
\midrule
\endfirsthead
\caption[]{\supptitle{(continued)}}\\
\toprule
\hd[l]{\textbf{Measure}} & \hd[r]{\textbf{DroneVehicle}} & \hd[r]{\textbf{VisDrone}} & \hd[r]{\textbf{SeaDronesSee}} \\
\midrule
\endhead
\bottomrule
\endfoot
Onboard model (YOLO26n), AP50--95 & 0.434 & 0.246 & 0.549 \\*
Ground model (YOLO26x), AP50--95 & 0.463 & 0.304 & 0.563 \\
\end{longtable}}

\end{document}